\documentclass{template}
\usepackage{latexsym,flafter}
\renewcommand{\cite}{\citep}

\usepackage{tikz}
\usetikzlibrary{positioning,fit,calc,arrows.meta}
\usepackage{forest}
\usepackage{pifont}

\newcommand{\cmark}{\ding{51}}

\definecolor{axisblue}{RGB}{47,84,132}
\definecolor{axisblueL}{RGB}{224,233,244}
\definecolor{axisgreen}{RGB}{60,110,72}
\definecolor{axisgreenL}{RGB}{226,239,229}
\definecolor{axisorange}{RGB}{164,96,38}
\definecolor{axisorangeL}{RGB}{247,235,222}
\definecolor{axispurple}{RGB}{98,70,126}
\definecolor{axispurpleL}{RGB}{237,230,243}
\definecolor{axisgray}{RGB}{90,90,90}
\definecolor{axisgrayL}{RGB}{236,236,236}
\newcommand{\store}{\mathcal{M}_u}               %
\usepackage{amsmath}
\usepackage{amssymb}
\usepackage{array}
\newcolumntype{L}[1]{>{\raggedright\arraybackslash}p{#1}}
\usepackage{booktabs}
\usepackage{iftex}
\ifXeTeX
  \usepackage{newunicodechar}
  \newunicodechar{—}{\textemdash}
\fi
\usepackage{cleveref}

\providecommand{\Description}[2][]{}

\title{Personalizing Multimodal Large Language Models: Targets, Capabilities, and Mechanisms}

\makeatletter
\def\@author{%
  {\Authfont Rongpei Hong \qquad Jian Lang \qquad Fan Zhou\par}
  \vspace{4pt}
  {\Affilfont University of Electronic Science and Technology of China, Chengdu, China\par}
  {\Affilfont\texttt{rongpei.hong@std.uestc.edu.cn} \quad
    \texttt{jian\_lang@std.uestc.edu.cn} \quad
    \texttt{fan.zhou@uestc.edu.cn}\par}}
\makeatother
\correspondingauthor{Fan Zhou}
\begin{document}
\begin{abstract}
Personalizing general multimodal large language models (MLLMs) into assistants that are familiar with an individual's concepts, preferences, interaction histories, and experiences has emerged as a growing research frontier. 
However, existing analyses provide partial guidance:
the only review on multimodal personalization examines the utilization of user information in individual downstream tasks \textit{without} investigating assistant-level personalization, text-only reviews overlook multimodal challenges, and general MLLM overviews primarily focus on user-agnostic architectures and capabilities.
To bridge this gap, we present a comprehensive analysis organized around three fundamental questions.
First, \textbf{what are the personalization targets of MLLMs?}
Second, \textbf{what can personalized MLLMs do?} 
Third, \textbf{how is MLLM personalization achieved?} 
Therefore, we consolidate fragmented literature and provide a structured foundation for developing the next generation of user-specific multimodal assistants.

\end{abstract}
\maketitle

\begin{figure*}[!htbp]
    \centering
    \includegraphics[width=1\linewidth]{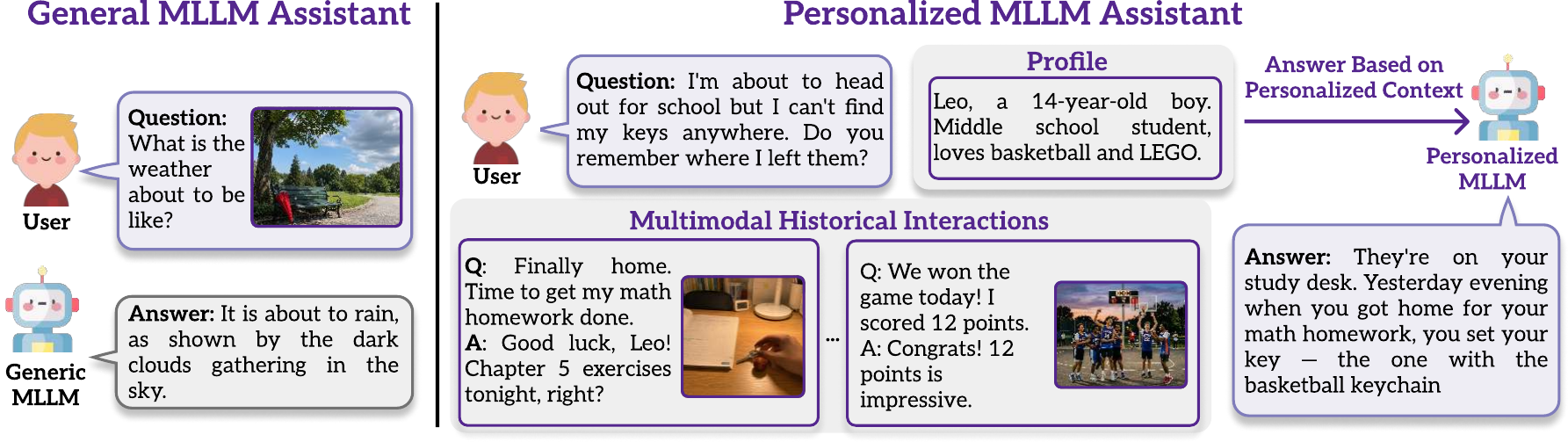}
    \caption{Comparison between a general MLLM assistant and a personalized MLLM assistant. While the former responds based on the current multimodal query and general knowledge, the latter additionally leverages user profiles and multimodal historical interactions to generate responses grounded in user-specific context.}
    \Description{Two side-by-side dialogue examples. On the left, a general assistant answers a weather question using only the attached photo and general knowledge. On the right, a personalized assistant answers where the user left his keys by additionally reading a short user profile and a series of past image-dialogue turns, recovering the location from the user's own history.}

    \label{fig:intro}
\end{figure*}

\section{Introduction}\label{sec:intro}

The success of large language models (LLMs)~\cite{brown2020gpt3,openai2023gpt4} has given rise to multimodal large language models (MLLMs), which achieve strong performance on tasks such as visual question answering (VQA)~\cite{antol2015vqa}, automatic speech recognition (ASR)~\cite{radford2023whisper}, and multimodal content generation.
Their versatility stems from the generality of their representations, yet this generality means they \textit{encode no knowledge of any user}.
Human perception and interaction with the world are inherently \textit{personalized} and individual-specific.
Real-world requests are often grounded in a user's particular objects, relationships, habits, preferences, and past experiences.
For example, when asking ``is my dog in this photo?'', a user expects the model to recognize a specific Labrador among visually similar dogs~\cite{nguyen2024yollava,alaluf2024myvlm}.
In such cases, general knowledge alone is insufficient.
The model must condition its perception, reasoning, generation, or action on user-specific information~\cite{rahimi2025user}.
We refer to this capability as \textbf{MLLM personalization}, i.e., the adaptation of an MLLM to an individual's concepts (also called personal concepts, such as the user's pets or friends), preferences, memories, and lived experiences.
\Cref{fig:intro} contrasts a general MLLM assistant with a personalized one, where the latter provides tailored  responses to individuals.

Research interest in this direction has grown quickly since the pioneering studies of MyVLM~\cite{alaluf2024myvlm} and Yo'LLaVA~\cite{nguyen2024yollava}, which demonstrated the feasibility of adapting frozen vision-language models (VLMs) to user-enrolled concepts from a small number of reference images, and TAME~\cite{hong2026tameing} and PersonaVLM~\cite{nie2026personavlm}, which pioneer MLLM personalization under long-context scenarios.
Despite this rapid progress, existing studies remain fragmented across communities and often investigate personalization from different perspectives, making it difficult to establish a unified understanding:

\textbf{(1) Lack of a dedicated summary on personalized MLLM assistants.}
To date, only \citep{wu2024personalizedmllmsurvey} has examined personalization in multimodal scenarios.
It primarily discusses how user information is utilized in individual downstream tasks, such as image generation and recommendation.
However, the emerging body of research on personalized MLLM assistants that support user-specific understanding, generation, and action (the central focus of this work) has not yet been systematically reviewed.
On the other hand, summaries of personalized text-only LLMs~\cite{liu2025personalizedllmsurvey,zhang2025personalization,tseng2024twotales} do not cover multimodal-specific personalization capabilities, such as visual recognition, image generation, and embodied interaction.

\textbf{(2) General MLLM summaries do not systematically examine personalization.}
General MLLM summaries~\cite{yin2024mllmsurvey,qin2025synergy,ma2026unifiedmllm} examine user-agnostic capabilities, such as multimodal perception and reasoning.
MLLM personalization instead investigates how these capabilities can be adapted to individual users according to their concepts, preferences, and experiences.
\begin{figure*}[t]
    \centering
    \includegraphics[width=0.9\linewidth]{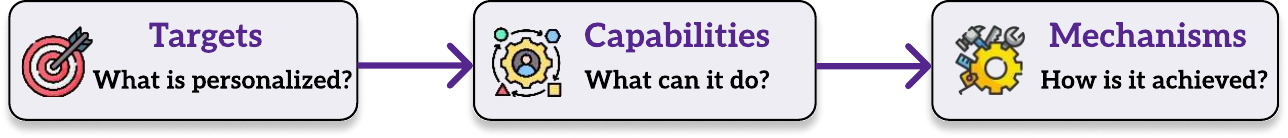}
    \caption{Overview of the analytical framework, organized around three questions on MLLM personalization.}
    \label{fig:roadmap}
\end{figure*}

To bridge this gap, we systematically analyze the rapidly evolving landscape of MLLM personalization through three fundamental questions, as illustrated in \Cref{fig:roadmap}.
\textbf{(1) What are the personalization targets of MLLMs?}
We identify three personalization targets (static one-shot, contextualized, and long-term personalization), distinguished by the amount and persistence of user-specific context.
\textbf{(2) What can personalized MLLMs do?}
We summarize five major capabilities: personalized recognition and grounding, answer generation, image generation, editing, and action.
\textbf{(3) How is MLLM personalization achieved?}
We organize existing methods from two complementary perspectives: signal pathways (context, representation, and system levels) and training regimes (train-per-user, train-once, and train-never).
We elaborate on these three aspects in \Cref{sec:targets,sec:capabilities,sec:mechanisms}, respectively, and then review applications (\Cref{sec:applications}), evaluation (\Cref{sec:evaluation}), and open challenges (\Cref{sec:challenges}).
Supplementary background and research context are provided in the following subsections.

We conducted a systematic literature search. Specifically, we searched the proceedings of ten major AI conferences (AAAI, ACL, COLM, CVPR, ECCV, EMNLP, ICCV, ICLR, ICML, and NeurIPS), supplemented by arXiv and OpenReview to capture preprints and relevant studies from other venues (e.g., KDD and TMLR). 
Our search queries combined personalization-related terms (e.g., personalized, user-specific, and personal concept) with model-related terms (e.g., MLLM, VLM, and VLA). 
We further expanded our coverage through backward snowballing from the related work sections of selected papers. 
Following an initial screening of titles and abstracts, we reviewed the full texts of candidate papers and retained those that both involve non-textual modalities (e.g., images, video, or embodied action) and adapt MLLM-based systems to user-specific concepts, identities, preferences, or interaction histories. 
We excluded studies focusing exclusively on diffusion-based subject-driven generation or text-only LLM personalization. 
Finally, we examined each included study along six dimensions, namely benchmarks, personalization targets, capabilities, signal pathways, training regimes, and applications, yielding 47 systems and 38 benchmarks.

\subsection{Model Families and Capability Background}\label{app:background}
Open-weight MLLM families such as LLaVA~\cite{liu2023llava}, Qwen-VL~\cite{bai2023qwenvl}, and InternVL~\cite{chen2024internvl}, with proprietary systems including GPT-4o~\cite{openai2024gpt4o}, GPT-5~\cite{openai2025gpt5}, and Gemini~\cite{gemini2023}, serve hundreds of millions of users across tasks from visual question answering to content synthesis~\cite{yin2024mllmsurvey}.
The capability envelope continues to widen, as unified architectures such as Chameleon~\cite{chameleonteam2024}, Show-o~\cite{xie2025showo}, and Emu3~\cite{wang2024emu3} fold understanding and generation into a single token stream, while vision-language-action (VLA) models such as RT-2~\cite{brohan2023rt2} and OpenVLA~\cite{kim2024openvla} extend the paradigm to physical behavior.

\subsection{Additional User Scenarios}
Beyond the pet example in \Cref{sec:intro}, user-specific requests arise in many scenarios.
When discussing a home video, the user may expect family members to be identified by name~\cite{shi2025pvchat}.
A wearable assistant answering ``where did I leave my keys?'' must retrieve relevant moments from hours of egocentric footage~\cite{xiao2026ego}, while a household robot instructed to ``bring my cup'' must distinguish the user's mug from visually similar objects~\cite{lee2026bring}.
Likewise, an autonomous driving system asked to ``drive the way I do'' must capture the driver's braking, merging, and decision-making patterns~\cite{wang2026drive}.
As illustrated in \Cref{fig:intro}, such personalization is essential for transforming a capable MLLM into a useful assistant.

\subsection{Research Context and Scope}
Since the pioneering studies of MyVLM~\cite{alaluf2024myvlm} and Yo'LLaVA~\cite{nguyen2024yollava}, subsequent efforts have substantially expanded the scope of MLLM personalization, progressing from single-concept recognition in static images to multi-concept settings and temporally richer video-based personalization~\cite{an2024mcllava,shi2025pvchat}, training-free and retrieval-based adaptation~\cite{seifi2026personalization,hao2025rap,das2025training}, online enrollment~\cite{zheng2026pearl,bai2025onlinepvlm}, and long-term multimodal memory~\cite{hong2026tameing,nie2026personavlm,feng2026m2a}. Meanwhile, recent advances in reinforcement learning~\cite{oh2025repic,liang2026mmr,shen2026unisynergy}, unified multimodal understanding and generation~\cite{an2026unictokens,zhong2026unified}, egocentric experience modeling~\cite{xiao2026ego,tang2026egomemory,mei2026according}, and personalized embodied agents~\cite{kwon2026embodied,lee2026personalizing,wang2026drive} have further broadened the boundary of personalized multimodal assistants.

Existing summaries have not kept pace with this expansion, for the two reasons in \Cref{sec:intro}.
The first reason extends to text-only personalization, as summaries on personalized text-only LLMs~\cite{liu2025personalizedllmsurvey,zhang2025personalization,tseng2024twotales} mainly cover language-based services such as personalized dialogue, while personalized MLLM assistants extend personalization to visual and embodied scenarios, like personal-object recognition, multimodal experience understanding, visual content generation, and user-specific action.

Therefore, as personalized MLLM assistants are becoming a cornerstone of the next generation of human-centered AI, a dedicated summarization is \textit{urgently needed} to comprehensively synthesize the field from the perspectives of personalization targets, capabilities, methodological paradigms, and evaluation practices, consolidating the fragmented literature and guiding the development of user-specific multimodal assistants.

Expanding on the overview in \Cref{sec:intro}, the paper is organized as follows. \ding{182} We answer the \textbf{question (1)} by formulating the general inference process of MLLMs and, on this basis, defining MLLM personalization in light of existing approaches (\underline{\textbf{\Cref{sec:targets}}}).
\ding{183} To answer the \textbf{question (2)}, we review the capabilities enabled by personalization, including recognition and grounding, answer generation, image generation, editing, and embodied action (\underline{\textbf{\Cref{sec:capabilities}}}).
\ding{184} To answer the \textbf{question (3)}, we analyze the mechanisms for achieving MLLM personalization, categorizing existing approaches along two complementary axes, namely the pathway through which user-specific information enters the model (context level, representation level, and system level) and the training regime through which the personalization ability is acquired (train-per-user, train-once, and train-never) (\underline{\textbf{\Cref{sec:mechanisms}}}).
\ding{185} We summarize representative applications in real-world scenarios and provide a systematic review of existing benchmarks, evaluation protocols, and metrics (\underline{\textbf{\Cref{sec:applications}}}, \underline{\textbf{\Cref{sec:evaluation}}}).
\ding{186} Finally, we discuss the open challenges and future directions, followed by the conclusion (\underline{\textbf{\Cref{sec:challenges}}}, \underline{\textbf{\Cref{sec:conclusion}}}).

\section{Personalization Targets: What Is MLLM Personalization?}

\label{sec:targets}

\subsection{Formulation of MLLMs}

\label{subsec:general-mllm-formulation}
\begin{figure*}
    \centering
    \includegraphics[width=1\linewidth]{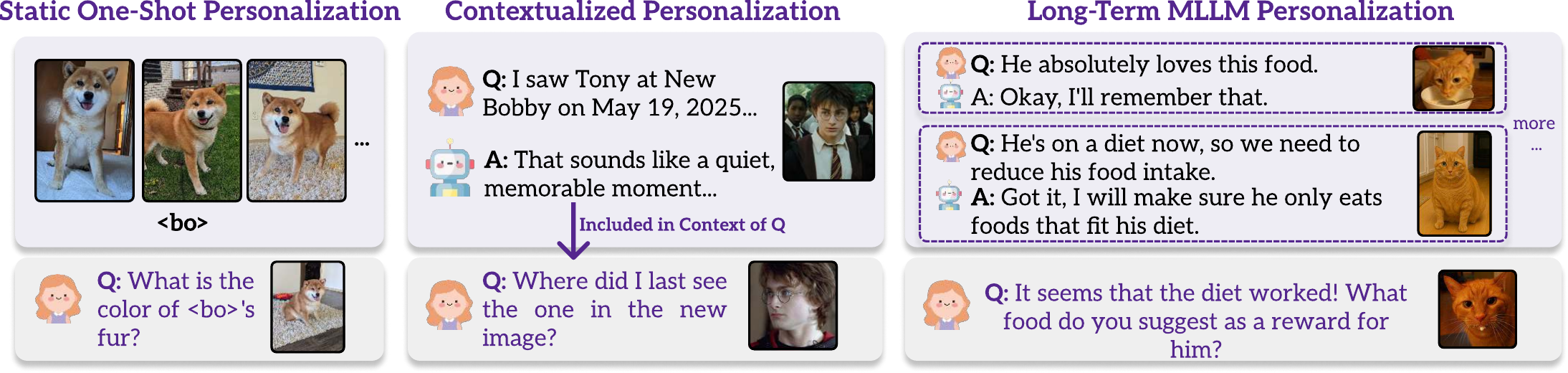}
    \caption{Illustration of three MLLM personalization targets with increasing dependence on context. }
    \label{fig:targets}
\end{figure*}

Let $\Phi_\theta$ denote a modern MLLM parameterized by $\theta$, which typically consists of modality encoders, modality--language interfaces, an autoregressive language decoder, and an output head (e.g., a diffusion head for visual generation)~\cite{yin2024mllmsurvey}.
Given a multimodal query $\mathcal{Q}=(x,\mathcal{X})$, where $x$ is a textual instruction and $\mathcal{X}$ contains the accompanying multimodal inputs, such as images, video, or audio, the model generates a response $\mathcal{R}=\Phi_\theta(\mathcal{Q})$.
A general-purpose MLLM relies primarily on population-level knowledge, whereas a personalized MLLM conditions its responses on user-specific information.
In the following, we organize the MLLM personalization targets of existing studies according to the \textbf{amount and persistence of personalized context} required to fulfill them.
\textbf{(1) Static one-shot personalization.} The personalized information is limited to a few visual references and the name of a specific entity, and the target is to recognize this entity and refer to it correctly in subsequent responses.
\textbf{(2) Contextualized personalization.} The personalized information further includes bounded attributes, preferences, or persona descriptions that can be fully provided within a single inference episode, and the target is to reason over this context and adapt the response accordingly.
\textbf{(3) Long-term personalization.} The personalized information consists of continuously evolving multimodal interaction histories, and the target is to maintain such histories, retrieve the evidence relevant to the current query, and generate a response grounded in the user's accumulated experience.
In \Cref{fig:targets}, these three levels correspond to static one-shot, contextualized, and long-term MLLM personalization.

\subsubsection{Input--Output Examples}\label{app:targets}

This subsection details how a standard MLLM $\Phi_\theta$, which consists of modality encoders, modality--language interfaces, and a language decoder (\Cref{subsec:general-mllm-formulation}), maps a multimodal query $\mathcal{Q}=(x,\mathcal{X})$ to a response.
The modality encoders extract features from $\mathcal{X}$, and the interfaces convert them into multimodal tokens aligned with the text embedding space.
These tokens and the textual instruction are fed into the language decoder to generate a textual response $\mathcal{R}=(r_1,\ldots,r_K)$ autoregressively.
At decoding step $k$, the next token is sampled as
\begin{equation}
    r_k \sim p_\theta(\cdot\mid\mathcal{Q},r_{<k})
    = \operatorname{softmax}\!\left(f_\theta(\mathcal{Q},r_{<k})\right),
    \label{eq:general-mllm}
\end{equation}
where $r_{<k}$ denotes the previously generated tokens and $f_\theta(\mathcal{Q},r_{<k})$ denotes the logits over the output vocabulary.
To make the formulation clear, we consider the simple image--text setting $\mathcal{Q}=(x,I)$. For example, $x$ may ask ``What is the person holding in this image?'', while $I$ is the image.
We use textual responses, since image and other modality outputs can be expressed analogously as conditional distributions over their output representations.

\subsection{Static One-Shot MLLM Personalization}

\label{subsec:static-personalization-formulation}
For a user $u$, let $\mathcal{E}_u=\{(\nu_j,\mathcal{V}^{\mathrm{ref}}_j)\}_{j=1}^{J}$ be an enrollment set, where $\nu_j$ is the user-assigned identifier of concept $j$ (e.g., ``Charlie'' or ``my mug'') and $\mathcal{V}^{\mathrm{ref}}_j$ contains a small set of reference images depicting that concept. Enrollment converts $\mathcal{E}_u$ into a fixed concept state $\mathcal{S}_u=\operatorname{Enroll}(\mathcal{E}_u)$. Given a single multimodal query $\mathcal{Q}$, the personalized MLLM must ground a query entity against the enrolled concepts and generate the response
\begin{equation}
    j^\star = \operatorname{Match}(\mathcal{Q},\mathcal{S}_u),
    \qquad
    \mathcal{R}=\Phi_\theta(\mathcal{Q};\mathcal{S}_u),
    \label{eq:static-personalization}
\end{equation}
where $j^\star\in\{1,\ldots,J\}\cup\{\varnothing\}$ indicates the personal concept or that no enrolled concept is present. When $j^\star\neq\varnothing$, a correct response must discriminate that instance from visually similar members of its category and refer to it using $\nu_{j^\star}$ instead of only a category-level description. The term \emph{one-shot} characterizes the answering episode, not the number of enrollment images. The reference set may contain multiple views, but $\mathcal{S}_u$ is fixed during inference, the response depends on no earlier dialogue, and the exchange does not update the state.

\subsubsection{Enrollment Examples and Identity Binding}

While MLLMs exhibit visual understanding, they still follow a one-size-fits-all paradigm. Given an image of a user-specific entity (e.g., a user's dog), an MLLM can recognize generic visual concepts but cannot associate them with the corresponding user-specific identity.
To enable user-tailored visual understanding, early studies like MyVLM~\cite{alaluf2024myvlm} and Yo'LLaVA~\cite{nguyen2024yollava} initiate the task of MLLM personalization. They focus on establishing personalized bindings between user-specific concepts~\footnote{In this paper, we use \emph{user-specific concepts} and \emph{personal concepts} to denote entities associated with a user, such as the user's dog, Moqi.} and their visual appearances from a small set of user-provided references, and applying these bindings to an independent multimodal query.
In \Cref{eq:static-personalization}, the personalized concept state $\mathcal{S}_u$ is an abstract interface that may retain the reference examples themselves~\cite{hao2025rap,seifi2026personalization,das2025training,bai2025onlinepvlm,seifi2026ego,yang2025smalllarge,oh2025repic} or encode them in learned model parameters~\cite{alaluf2024myvlm,nguyen2024yollava,shi2025pvchat,sundaram2025personalized}.
For example, recognizing a dog is insufficient if the enrolled dog is Charlie and the question requires Charlie's identity. The personalization target is therefore not merely category recognition, but the composition of \emph{instance grounding} and \emph{personal lexical binding}.

Because $\mathcal{S}_u$ stays fixed during inference and the response depends on no earlier dialogue, static one-shot personalization involves no interaction-dependent context, which distinguishes it from the next two targets.

\subsection{Contextualized MLLM Personalization}

\label{subsec:contextualized-personalization-formulation}
Contextualized personalization considers a bounded user-specific context package $\mathcal{C}_u=(\mathcal{L}_c,\mathcal{V}_c)$, where $\mathcal{L}_c$ provides linguistic declarations about a persona or personal concept and $\mathcal{V}_c$ contains the associated images or videos.
Since not every element of $\mathcal{C}_u$ is useful for a given query, we expose context utilization explicitly as
\begin{equation}
    \mathcal{C}^{\star}_u
    = \operatorname{Activate}(\mathcal{Q},\mathcal{C}_u),
    \quad
    \mathcal{R}
    = \Phi_\theta(\mathcal{Q};\mathcal{C}^{\star}_u),
    \label{eq:contextualized-personalization}
\end{equation}
where $\operatorname{Activate}(\cdot)$ denotes the selection, aggregation, or internal attention needed to make the query-relevant personal evidence operative.
A correct response must be grounded in the activated evidence $\mathcal{C}^{\star}_u$, and it should rely neither on generic model priors nor on irrelevant parts of the context.
What separates this target from long-term personalization is the lifetime of $\mathcal{C}_u$. The entire context is supplied within the current inference episode, so the model never has to search or update a persistent history.

\subsubsection{Context Packages and Lifecycle Boundaries}

Beyond visual concept identification, later studies recognize that personalized understanding often requires contextual information beyond a fixed identity binding.
In real-world scenarios, a personalized entity is rarely isolated, and its meaning is shaped by associated attributes, relationships, preferences, and demonstrated behaviors.
Therefore, contextualized personalization explores how MLLMs can leverage additional user-specific contexts to generate more customized responses, moving beyond merely grounding a visual concept.
Along with the current query $\mathcal{Q}$, which may also contain textual and visual components, the model utilizes the bounded context package $\mathcal{C}_u$ of \Cref{subsec:contextualized-personalization-formulation} as additional conditioning information for personalized response generation. This target covers, for example, reasoning about a person's relationships, comparing a user's current behavior with provided reference demonstrations, or answering according to preferences evidenced by the supplied multimodal context~\cite{xue2026personal,oh2026contextualized,kim2025mmpb}.
The $\operatorname{Activate}(\cdot)$ operator of \Cref{eq:contextualized-personalization} need not be a separate retrieval module. When all supplied evidence is relevant, it may reduce to using $\mathcal{C}_u$. Once the response is produced, neither $\mathcal{Q}$ nor $\mathcal{R}$ is assumed to become personalization evidence for a future request. Compared with static one-shot personalization, the context supports compositional reasoning beyond concept naming. Compared with long-term personalization, the system is responsible for \emph{using} an already supplied context, not for continually locating it within an expanding personal history.

\subsection{Long-Term MLLM Personalization}

\label{subsec:long-term-personalization-formulation}
Long-term personalization places the MLLM in a persistent interaction process.
At interaction turn $t$, let $\mathcal{H}_{u,<t}=\langle h_{u,1},\ldots,h_{u,t-1}\rangle$ denote the temporally ordered history of user $u$, with each interaction record defined as $h_{u,i}=\langle\mathcal{Q}_{u,i},\mathcal{R}_{u,i}\rangle$. For every new query $\mathcal{Q}_{u,t}$, the system must activate the portion of this history that is useful at the current turn, generate a history-grounded response, and then extend the history, i.e.,
\begin{equation}
\begin{gathered}
    \mathcal{C}^{\star}_{u,t}
= \operatorname{Activate}(\mathcal{Q}_{u,t},\mathcal{H}_{u,<t}),
\quad\\
\mathcal{R}_{u,t}
= \Phi_\theta(\mathcal{Q}_{u,t};\mathcal{C}^{\star}_{u,t}),
\quad\\
\mathcal{H}_{u,\leq t}
= \mathcal{H}_{u,<t}\mathbin{\Vert}
\left\langle\mathcal{Q}_{u,t},\mathcal{R}_{u,t}\right\rangle ,
\end{gathered}
\end{equation}
where $\Vert$ denotes temporal append. Unlike a one-time context package, $\mathcal{H}_{u,<t}$ is persistent, grows after every interaction, and can contain redundant, conflicting, or outdated evidence~\cite{mei2026according,li2026longmp}.
Therefore, the context is query-dependent and must be re-activated at each turn, so that the model recovers the evidence, ignores unrelated records, and follows the most recent evidence when the user's preferences have changed.
We write $\store$ for the persistent store holding a user's enrolled references or distilled history.

\subsubsection{History Accumulation and Activation Details}

While contextualized personalization goes beyond fixed identity binding by incorporating richer user-specific contexts, these contexts are typically provided as bounded and static conditions for a particular, one-time interaction.
In real-world applications, however, a personalized MLLM assistant is expected to serve as a lifelong companion that continuously interacts with users, gradually acquiring knowledge about their evolving preferences, routines, relationships, and experiences.
Therefore, a more practical and challenging goal is to develop long-term personalized MLLMs that can learn from and reason over accumulated multimodal interactions over time.
Because each query $\mathcal{Q}_{u,i}$ in the history $\mathcal{H}_{u,<t}$ of \Cref{subsec:long-term-personalization-formulation} is multimodal under the general definition above, the history can accumulate language, images, videos, and other observations together with the assistant's responses. It can consequently encode user-specific entities, preferences, relationships, habits, and experiences that were not known when the model was trained.
The activation operator may inspect raw interaction records or operate over an incrementally managed personal store $\store$ derived from them, and it may retrieve, compress, or reconcile multiple records before handing a compact context to the MLLM.
These are different implementations of the same functional requirement~\cite{hong2026tameing,nie2026personavlm,nguyen2026personal,zheng2026pearl,ray2026gdp,chang2026pertouch}.

\section{Personalization Capabilities: What Can Personalized MLLMs Do?}

\label{sec:capabilities}
\begin{figure*}[t]
    \centering
    \includegraphics[width=1\linewidth]{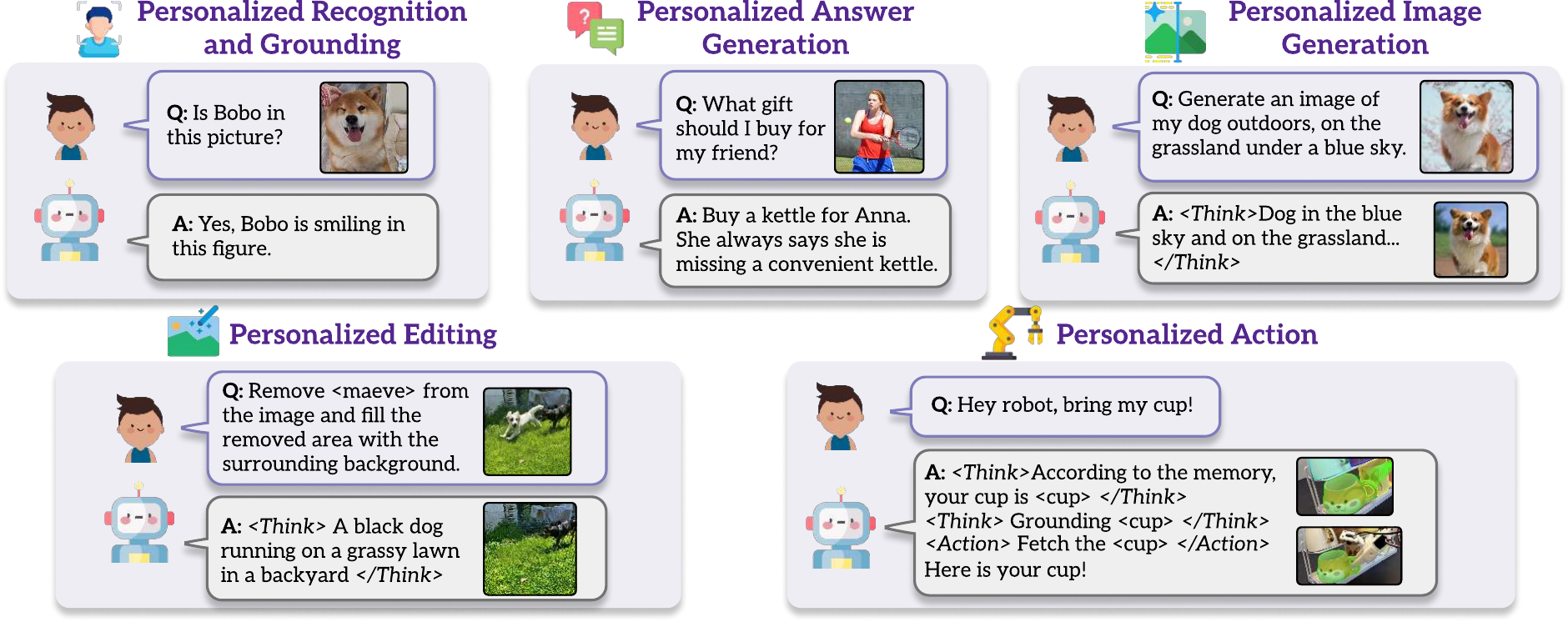}
    \caption{An illustration of five major capabilities of personalized MLLMs.}
    \label{fig:caps}
\end{figure*}

\Cref{fig:caps} illustrates the five capabilities that existing personalized MLLMs provide.

Whereas~\Cref{sec:targets} defines MLLM personalization by organizing existing studies according to the degree of contextualization associated with the personalized subject, ranging from static one-shot and contextualized to long-term personalization, this section turns to the \textbf{capabilities driven by these personalization targets}.
Specifically, we ask what a personalized MLLM assistant can do once it has acquired the relevant user-specific information, for example, whether it can recognize a personalized object, answer questions about it, generate or edit visual content, or perform user-specific actions.
Accordingly, \Cref{fig:caps} summarizes five capabilities, namely \ding{182} \underline{\textbf{personalized recognition}}, \ding{183} \underline{\textbf{answer generation}}, \ding{184} \underline{\textbf{image generation}}, \ding{185} \underline{\textbf{editing}}, and \ding{186} \underline{\textbf{action}}.
\Cref{tab:corpus} records which of these five capabilities each system delivers.
These capabilities remain unevenly developed, with recognition and answer generation dominating the current literature, image generation increasingly supported by unified architectures, and personalized editing and action remaining at an early stage.

\subsection{Personalized Recognition and Grounding}

\label{sec:cap-recog}

Recognition is the foundational capability, which determines whether and where a user's entity appears in the visual input~\cite{alaluf2024myvlm,nguyen2024yollava}.
Modern MLLMs already excel at category-level classification, so the difficulty lies in \emph{instance-level discrimination}. The model must tell the user's cup apart from every visually similar cup, which is the regime in which category-level pretraining provides the least leverage.

\subsubsection{Recognition and Grounding: Additional Studies}\label{app:capabilities}

Because personalized recognition hinges on instance-level discrimination (\Cref{sec:cap-recog}), hard negatives recur, both as training signal and as evaluation probe.
For example, Yo'LLaVA~\cite{nguyen2024yollava} mines look-alike negatives from web-scale data, while Concept-as-Tree~\cite{an2025concept} synthesizes negatives at controlled difficulty levels. Similarly, PeKit~\cite{seifi2026personalization} tests against counterfeit instances, and R2P~\cite{das2025training} builds its benchmark around visual ambiguity.
From this binary-verification origin, the capability extends along three axes.
For \emph{spatial grounding}, MC-LLaVA~\cite{an2024mcllava} localizes multiple registered concepts within a single image by pairing jointly trained concept tokens with an inference-time set-of-mark prompt, and PRPG~\cite{sundaram2025personalized} pushes to instance-level detection and segmentation.
For \emph{temporal grounding}, PVChat~\cite{shi2025pvchat} tracks a subject across video from a single reference clip, and PEARL~\cite{zheng2026pearl} handles mid-stream concept registration, including actions.
For \emph{grounding under adverse conditions}, GDP~\cite{ray2026gdp} exploits graph associations among co-occurring entities to recognize faces under occlusion and non-frontal views, while MyEgo~\cite{xiao2026ego} tackles egocentric video in which the camera wearer's belongings must be identified despite the owner being largely invisible.
In embodied settings, POLAR~\cite{lee2026personalizing} grounds the user-intended object from accumulated interactions and VAP~\cite{lee2026bring} resolves personal objects among same-category distractors as a precondition for manipulation.
Recognition is accordingly the most mature personalization capability, with benchmarks now spanning hard-negative identification, spatial and temporal grounding, and robustness under occlusion and adverse viewpoints.

\subsection{Personalized Answer Generation}

\label{sec:cap-answer}

Answer generation covers textual output, from captioning and single-turn question answering to multi-turn dialogue.
The literature falls into three families, distinguished by \emph{what} is personalized.
The \emph{referential} family inserts the correct identifier into standard outputs.
The \emph{contextual} family adapts the content to the user, not merely the referring expressions.
The \emph{long-term} family produces answers that reflect a user model that evolves across sessions.
A distinct thread, \emph{memory question answering}, treats the user's archive as the knowledge base.

\subsubsection{Answer Generation: Additional Studies}

The core difficulty of personalized answer generation (\Cref{sec:cap-answer}) is that a correct answer is not necessarily a personalized one, so the model must go beyond a factually adequate response and adapt content to user-specific preferences, temporal context, and stylistic expectations.
In the referential family, MyVLM~\cite{alaluf2024myvlm} pioneered personalized captioning with concept heads, and RePIC~\cite{oh2025repic} hardens multi-concept captioning with reinforcement learning. In addition, Yo'LLaVA~\cite{nguyen2024yollava} and UniCTokens~\cite{an2026unictokens} answer attribute questions about enrolled concepts.
In the contextual family, CoViP~\cite{oh2026contextualized} conditions captions on accumulated visual-textual history, and User-VLM~360~\cite{rahimi2025user} tailors answers to a profile inferred in real time.
DEPER~\cite{xue2026deper} personalizes image description to a subject's visual attention, encoding (image, description, gaze or mouse trajectory) triplets into a subject embedding consumed by a frozen MLLM; unseen subjects enroll from five support triplets without gradient updates.
On the evaluation side, MMPB~\cite{kim2025mmpb} tests whether models honor stated preferences and remain consistent under distractor-filled dialogue.
In the long-term family, TAME~\cite{hong2026tameing} generates responses reflecting both persistent and recently changed concept attributes, PersonaVLM~\cite{nie2026personavlm} aligns output with a personality model updated over months, and M$^2$A~\cite{feng2026m2a} answers from co-evolving multimodal memory when relevant evidence lies far beyond the context window. LongMP-Bench~\cite{li2026longmp} evaluates this long-term dimension with multi-session persona tracking.
In memory question answering, ATM-Bench~\cite{mei2026according} resolves possessive references (``my dentist'') over years of heterogeneous media, while ACB~\cite{xue2026personal} and VisualMem~\cite{nguyen2026personal} answer from egocentric streams and implicit visual evidence, respectively. Jarvis~\cite{xu2025jarvis} likewise recalls fine-grained, identity-bearing details from a personal store.
The critical distinction cutting across these families is between \emph{mentioning the right name} and \emph{generating genuinely user-adapted content}.
The former is now reliably achievable, since retrieval or concept tokens suffice to insert the correct identifier, and recognition accuracy on this task exceeds 90\% in current systems.
The latter remains substantially harder, requiring preference-following (honoring a stated dislike even when the generic response would ignore it), temporal consistency (not contradicting what the system said three sessions ago), stylistic alignment (matching the user's register and verbosity expectations), and evidential calibration (avoiding unsupported personal claims when history is incomplete).
Current systems score markedly lower on these properties, which are measured by win-rate comparisons, consistency/update pairs, and LLM-judge protocols instead of identifier recall~\cite{kim2025mmpb,nie2026personavlm}, confirming that name insertion and reliable content adaptation are distinct competences with different scaling trajectories.

\subsection{Personalized Image Generation}

\label{sec:cap-imgen}

Personalized image generation synthesizes visual content tailored to an individual user rather than population-level priors~\cite{xu2025personalizedgeneration}.
This capability spans two complementary goals: \emph{subject-driven identity fidelity}, which renders a specific enrolled entity rather than a generic member of its category in novel compositions, and \emph{preference-driven visual imagination}, which fills in the unspecified visual dimensions of everyday prompts according to the user's accumulated aesthetic and domain preferences.
In both regimes, personalized synthesis couples what the model \emph{knows} about the user or concept with what it \emph{renders}.

\subsubsection{Image Generation: Additional Studies}

Subject-driven generation predates the MLLM era, as Textual Inversion~\cite{gal2023textualinversion} and DreamBooth~\cite{ruiz2023dreambooth} adapt diffusion models per subject, while encoder-based variants such as ELITE~\cite{wei2023elite} and IP-Adapter~\cite{ye2023ipadapter} remove per-subject optimization.
MLLM-native systems instead couple understanding and rendering (\Cref{sec:cap-imgen}) within a shared multimodal backbone.
On the subject-driven side, Yo'Chameleon~\cite{nguyen2025yochameleon} first embedded personal subjects into a unified early-fusion model~\cite{chameleonteam2024} using task-separated soft tokens, whereas UniCTokens~\cite{an2026unictokens} showed that unified concept tokens outperform separated ones and enable \emph{knowledge-driven generation}, rendering a concept in configurations (e.g., wearing its hat) known only from stored facts.
MM-R1~\cite{liang2026mmr} achieves zero-shot personalized generation by reasoning over reference images with a cross-modal chain of thought before rendering, and Sync-R1~\cite{shen2026unisynergy} closes the loop with reinforcement learning so understanding and generation refine each other.
On the preference-driven side, VPTT~\cite{abdal2026vptt} conditions synthesis on a contextualized persona gallery so outputs visually match the user's own style, while \citet{lang2027vimg} formulate \emph{personalized visual imagination} (VIMG) over long-term human--MLLM interactions: given an under-specified daily prompt (e.g., ``Draw me a dog''), their VIMGer model reinforces a unified multimodal backbone to filter relevant history, infer latent global, domain, and sub-domain preferences, and realize the resulting specification.
Across both threads, the capability is consolidating around unified architectures, with evaluation expanding from identity similarity and prompt alignment to knowledge-driven fidelity and preference-aligned visual imagination (\Cref{app:eval-metrics}).

\subsection{Personalized Editing}

\label{sec:cap-edit}

Editing modifies an image of the personal concept according to a natural-language instruction~\cite{zhong2026unified}.
It is harder than generation because an edit must change only what the instruction requests while keeping the concept's identity intact. The model therefore has to separate identity-defining attributes, which must be preserved, from incidental ones such as pose or background, which may change. Generation can sidestep this separation because it renders the whole image anew.

\subsubsection{Editing: Additional Studies}

OmniPersona~\cite{zhong2026unified} addresses concept-centric editing within a unified architecture sharing identity representations across understanding, generation, and editing.
PerTouch~\cite{chang2026pertouch} takes a complementary direction with personalized retouching, in which a VLM agent interprets both explicit region-attribute-strength instructions and weak requests (``optimize this image''), driving a diffusion backbone with region-level parameter maps.
A feedback-driven rethinking loop lets the agent iteratively revise control values, and user-confirmed parameters are stored by scene semantics so preferences persist across sessions.
VPTT~\cite{abdal2026vptt} extends personalized editing evaluation to persona-conditioned edits, judging whether a result could pass as the persona's own content.
Although the capability has broadened, personalized editing remains under-explored relative to its prominence in frontier assistants (\Cref{sec:challenge-tasks}).

\subsection{Personalized Action}

\label{sec:cap-action}

Action extends personalization from words and pixels to physical behavior.
Vision-language-action (VLA) models~\cite{brohan2023rt2,kim2024openvla} generalize well to categorical instructions but fail on possessives, because ``bring \emph{my} cup'' requires acting on one instance among look-alikes.

\begin{table}[t]
\centering
\caption{Capability coverage across personalization targets. \cmark{} indicates that systems deliver the capability.} %
\label{tab:cap-target}
\small
\renewcommand{\arraystretch}{1.15}
\setlength{\tabcolsep}{0pt}
\begin{tabular*}{\columnwidth}{@{\extracolsep{\fill}}lccc@{}}
\toprule
Capability & \shortstack{Static} & Contextualized & Long-term \\
\midrule
Recognition       & \cmark & \cmark & \cmark \\
Answer generation & \cmark & \cmark & \cmark \\
Image generation  & \cmark & \cmark & \cmark \\
Editing           & \cmark & \cmark & \cmark \\
Action            & \cmark & \cmark & \cmark \\
\bottomrule
\end{tabular*}
\end{table}

\subsubsection{Action: Additional Studies}

Since generic vision-language-action models fail on possessive instructions such as ``bring my cup'' (\Cref{sec:cap-action}), VAP~\cite{lee2026bring} addresses this failure without any training, grounding the personal object from a few reference images and injecting the result as a visual highlight plus a rewritten instruction.
In household settings, MEMENTO~\cite{kwon2026embodied} demonstrates that embodied agents can recall what an object means to a user yet struggle to apply routine behavioral patterns to planning, while POLAR~\cite{lee2026personalizing} structures past interactions into a multimodal knowledge graph for implicit-reference resolution.
Drive-My-Way~\cite{wang2026drive} transfers the capability to autonomous driving, conditioning a VLA policy on a driver embedding learned from real traces so that the generated trajectory is recognizable as that driver's style.
Because personalization errors here carry physical consequences (the wrong cup is fetched, the wrong lane change is made), the field emphasizes correct-object metrics and closed-loop evaluation.

\subsection{Composition and Dependencies}

\label{sec:cap-compose}

Three structural observations emerge.
\textbf{First}, \emph{recognition serves as the gateway capability}. Generation fidelity is bounded by how well identity is captured, action requires instance grounding before manipulation, and long-term memory systems must re-identify entities across time and appearance change~\cite{ray2026gdp,zheng2026pearl}.
\textbf{Second}, although every capability--target cell in \Cref{tab:cap-target} has at least one representative system, depth of coverage remains strongly skewed. Recognition and answer generation are densely studied across all three targets, whereas personalized generation, editing, and action remain concentrated in specific niches: VPTT~\cite{abdal2026vptt} brings persona conditioning to contextualized generation and editing, PerTouch~\cite{chang2026pertouch} extends editing to cross-session retouching preferences, and VIMGer~\cite{lang2027vimg} extends image generation to long-term interaction histories, leaving broad multi-session creative and physical workflows thinly explored.
\textbf{Third}, capabilities are increasingly \emph{composed}.
This trajectory suggests that the taxonomy will describe facets of a single personalized competence.

\subsubsection{Evidence for Capability Composition}

Supporting the third observation of \Cref{sec:cap-compose}, the unified-model line demonstrates measurable synergy, since UniCTokens' progressive training lets understanding bootstrap generation and generation deepen understanding~\cite{an2026unictokens}, and its reinforcement-learning successor makes the coupling explicit by rewarding both directions~\cite{shen2026unisynergy}.
OmniPersona~\cite{zhong2026unified} extends the coupling to editing with decoupled token subspaces that reduce cross-task interference while sharing identity through a common backbone.

\section{Mechanisms for Personalization: How Is MLLM Personalization Achieved?}

\label{sec:mechanisms}

\begin{figure*}[t]
    \centering
    \includegraphics[width=1\linewidth]{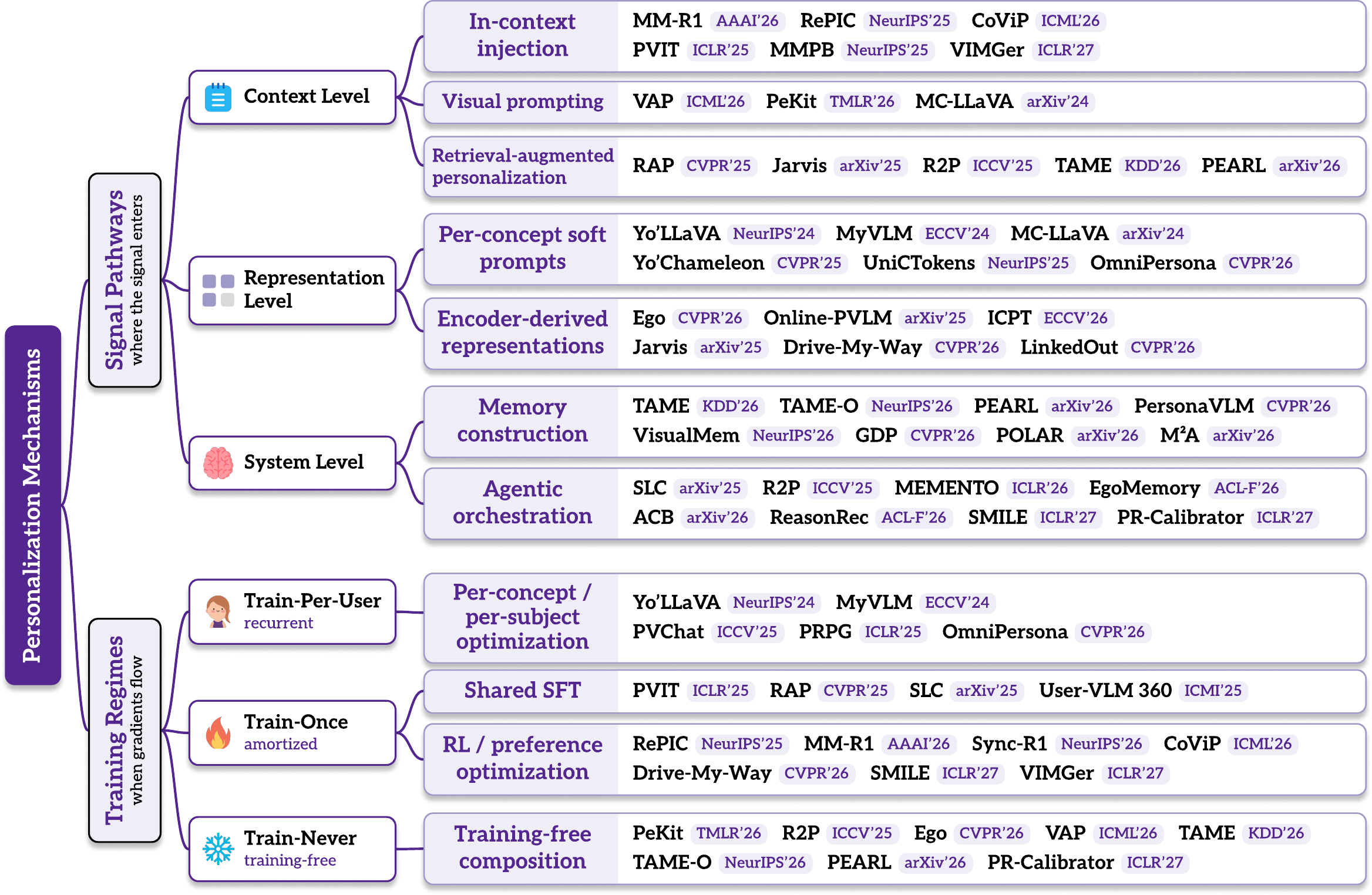}
    \caption{Two complementary taxonomies of personalization mechanisms.}
    \label{fig:mechanisms}
\end{figure*}

\begin{figure*}[t]
    \centering
    \includegraphics[width=1\linewidth]{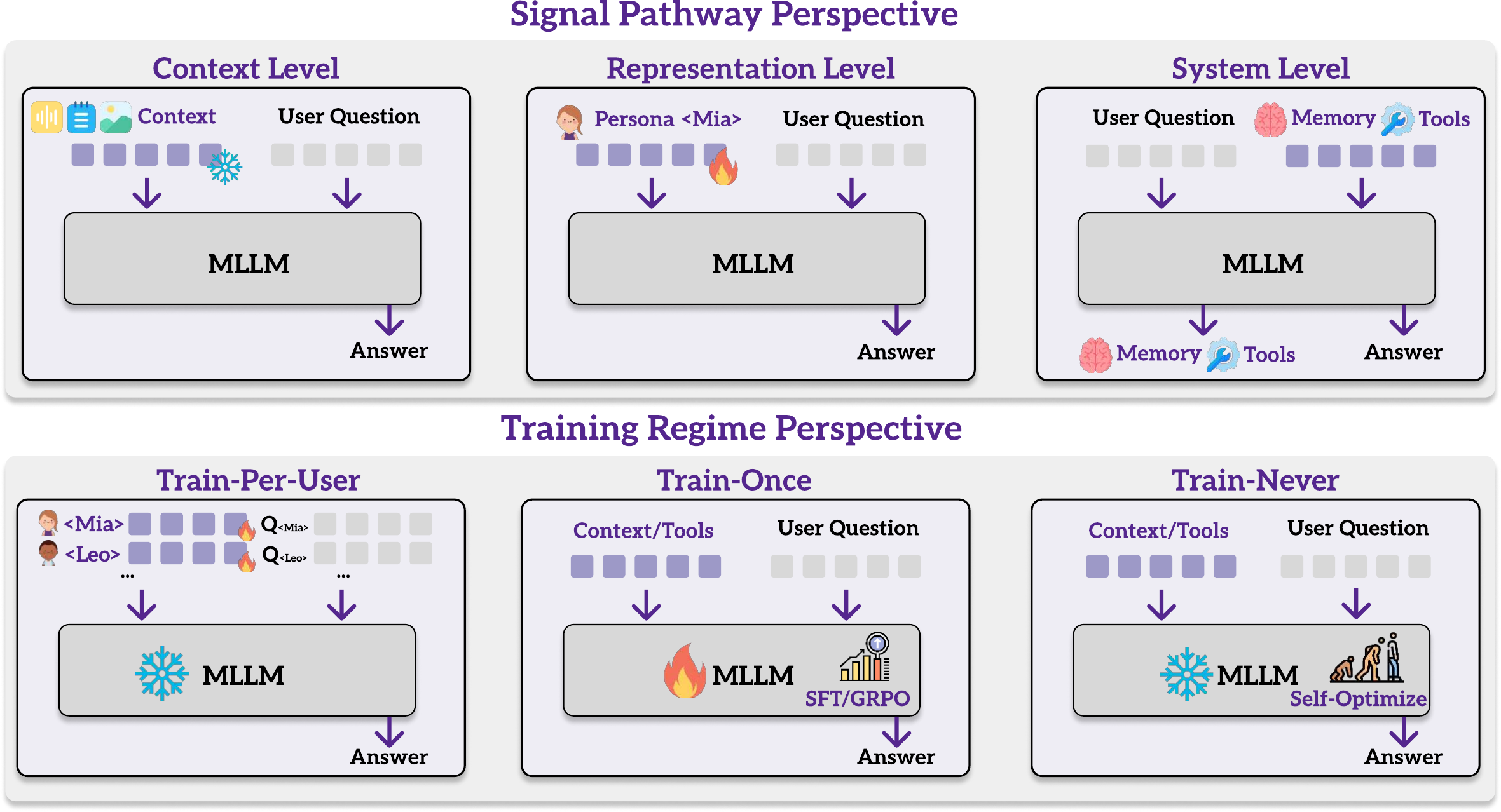}
    \caption{Schematic illustration of the two perspectives for analyzing MLLM personalization methods. }
    \label{fig:meth}
\end{figure*}

Having described what is personalized (\Cref{sec:targets}) and what a personalized MLLM can do (\Cref{sec:capabilities}), we turn to how the user-specific signal reaches the model (\Cref{fig:mechanisms,fig:meth}).
Two questions organize the answer.
The first asks \emph{where the personal signal enters the MLLM at inference time}, and we call this route the signal's \emph{carrier}, distinguishing three levels.
The second asks \emph{when gradient-based training occurs}, that is, whether the cost is paid for every user, once for all users, or never.
The two axes are complementary because training is not a delivery pathway. A training run, supervised or reinforcement-based, shapes the backbone's \emph{ability to exploit} a personal signal, which typically arrives through a context-, representation-, or system-level carrier.

\subsection{Method Inventory and Implementation Details}\label{app:methods}

\begin{table*}
\caption{Overview of the selected methods, organized by primary personalization target (\Cref{sec:targets}).
Target: St = static one-shot, Ctx = contextualized, LT = long-term.
Capabilities (\Cref{sec:capabilities}): Rec = recognition, Gen = answer generation, IGen = image generation, Edit = editing, Act = action.
Mechanisms (\Cref{sec:mechanisms}) are reported along the two complementary axes of the taxonomy.
Signal pathway (\Cref{sec:mech-pathways}): ICL = in-context injection, VisP = visual prompting, RAG = retrieval, SoftP = per-concept soft prompts, Enc = encoder-derived representations, Mem = memory construction, Agent = agentic orchestration, -- = no pathway of its own.
Training regime (\Cref{sec:mech-training}): PU = train-per-user, TO(SFT) and TO(RL) = train-once by shared supervised fine-tuning and by reinforcement or preference optimization, TN = train-never; Syn marks a proposed personalized data-synthesis pipeline.
\cmark{} marks papers proposing a benchmark (\Cref{tab:benchmarks-concept,tab:benchmarks-user}).}
\label{tab:corpus}
\centering
\scriptsize
\setlength{\tabcolsep}{3.5pt}
\begin{tabular*}{\textwidth}{@{\extracolsep{\fill}}llllllc@{}}
\toprule
Method & Venue & Target & Capabilities & \multicolumn{2}{c}{Mechanisms} & Bench. \\
\cmidrule(lr){5-6}
 & & & & Signal pathway & Training regime & \\
\midrule
\multicolumn{7}{l}{\emph{Primary target: Static one-shot personalization}}\\
\midrule
MC-LLaVA~\cite{an2024mcllava} & arXiv'24 & St & Rec, Gen & SoftP, VisP & PU & \cmark \\
MyVLM~\cite{alaluf2024myvlm} & ECCV'24 & St & Rec, Gen & SoftP & PU & \cmark \\
Yo'LLaVA~\cite{nguyen2024yollava} & NeurIPS'24 & St & Rec, Gen & SoftP & PU & \cmark \\
Jarvis~\cite{xu2025jarvis} & arXiv'25 & St & Gen & RAG, Enc & TN & \cmark \\
Online-PVLM~\cite{bai2025onlinepvlm} & arXiv'25 & St & Rec, Gen & Enc & TO(SFT) & \cmark \\
PRPG~\cite{sundaram2025personalized} & ICLR'25 & St & Rec & -- & PU, Syn & \cmark \\
PVChat~\cite{shi2025pvchat} & ICCV'25 & St & Rec, Gen & SoftP & PU, Syn & \cmark \\
PVIT~\cite{pi2024personalized} & ICLR'25 & St & Rec, Gen & ICL & TO(SFT), Syn & \cmark \\
R2P~\cite{das2025training} & ICCV'25 & St & Rec, Gen & RAG, Agent & TN & \cmark \\
RAP~\cite{hao2025rap} & CVPR'25 & St & Rec, Gen & RAG & TO(SFT), Syn & -- \\
RePIC~\cite{oh2025repic} & NeurIPS'25 & St & Rec, Gen & ICL & TO(RL) & -- \\
SLC~\cite{yang2025smalllarge} & arXiv'25 & St & Rec, Gen & Agent & TO(SFT) & -- \\
UniCTokens~\cite{an2026unictokens} & NeurIPS'25 & St & Rec, Gen, IGen & SoftP & PU & \cmark \\
Yo'Chameleon~\cite{nguyen2025yochameleon} & CVPR'25 & St & Rec, Gen, IGen & SoftP & PU & -- \\
CaT~\cite{an2025concept} & ECCV'26 & St & Rec, Gen & -- & PU, Syn & -- \\
Ego~\cite{seifi2026ego} & CVPR'26 & St & Rec, Gen & Enc & TN & -- \\
ICPT~\cite{li2026personalize} & ECCV'26 & St & Rec, Gen & Enc & TO(SFT) & -- \\
MM-R1~\cite{liang2026mmr} & AAAI'26 & St & IGen & ICL & TO(RL), Syn & -- \\
OmniPersona~\cite{zhong2026unified} & CVPR'26 & St & Rec, Gen, IGen, Edit & SoftP & PU & \cmark \\
PeKit~\cite{seifi2026personalization} & TMLR'26 & St & Rec, Gen & RAG, VisP & TN & \cmark \\
Sync-R1~\cite{shen2026unisynergy} & NeurIPS'26 & St & Rec, Gen, IGen & SoftP & PU, TO(RL) & \cmark \\
VAP~\cite{lee2026bring} & ICML'26 & St & Act & VisP & TN & \cmark \\
\midrule
\multicolumn{7}{l}{\emph{Primary target: Contextualized personalization}}\\
\midrule
MMPB~\cite{kim2025mmpb} & NeurIPS'25 & Ctx/St & Rec, Gen & ICL & TN & \cmark \\
MUSE~\cite{wang2025muse} & ACL-F'25 & Ctx & Gen & ICL & TN & \cmark \\
User-VLM~360~\cite{rahimi2025user} & ICMI'25 & Ctx & Rec, Gen & -- & TO(SFT), TO(RL) & \cmark \\
ACB~\cite{xue2026personal} & arXiv'26 & Ctx/LT & Rec, Gen & Mem, RAG, Agent & TN & \cmark \\
CoViP~\cite{oh2026contextualized} & ICML'26 & Ctx & Rec, Gen & ICL & TO(RL) & \cmark \\
DEPER~\cite{xue2026deper} & CVPR'26 & Ctx & Gen & Enc & TO(SFT) & -- \\
MyEgo~\cite{xiao2026ego} & CVPR'26 & Ctx & Rec, Gen & ICL & TN & \cmark \\
VPTT~\cite{abdal2026vptt} & CVPR'26 & Ctx & IGen, Edit & RAG & TN & \cmark \\
\midrule
\multicolumn{7}{l}{\emph{Primary target: Long-term personalization}}\\
\midrule
ATM-Bench~\cite{mei2026according} & arXiv'26 & LT & Rec, Gen & Mem, RAG & TN & \cmark \\
Drive-My-Way~\cite{wang2026drive} & CVPR'26 & LT/Ctx & Act & Enc & TO(RL) & \cmark \\
EgoMemory~\cite{tang2026egomemory} & ACL-F'26 & LT & Rec & Mem, RAG, Agent & TN & \cmark \\
GDP~\cite{ray2026gdp} & CVPR'26 & LT & Rec, Gen & Mem, RAG & TO(SFT) & \cmark \\
LinkedOut~\cite{zhang2026linkedout} & CVPR'26 & LT & Gen & Enc & TO(SFT) & -- \\
LongMP-Bench~\cite{li2026longmp} & ACL-F'26 & LT & Rec, Gen & Mem, RAG & TN & \cmark \\
M$^2$A~\cite{feng2026m2a} & arXiv'26 & LT & Gen & Mem, RAG, Agent & TN & \cmark \\
MEMENTO~\cite{kwon2026embodied} & ICLR'26 & LT & Rec, Act & Mem, RAG, Agent & TN & \cmark \\
PEARL~\cite{zheng2026pearl} & arXiv'26 & LT & Rec, Gen & Mem, RAG & TN & \cmark \\
PersonaVLM~\cite{nie2026personavlm} & CVPR'26 & LT & Gen & Mem, RAG, Agent & TO(RL) & \cmark \\
PerTouch~\cite{chang2026pertouch} & AAAI'26 & LT & Edit & Mem, RAG, Agent & TO(SFT) & -- \\
POLAR~\cite{lee2026personalizing} & arXiv'26 & LT & Rec, Act & Mem, RAG, Agent & TN & -- \\
ReasonRec~\cite{zhang2026reasonrec} & ACL-F'26 & LT & Gen & ICL, Agent & TO(SFT) & -- \\
TAME~\cite{hong2026tameing} & KDD'26 & LT & Rec, Gen & Mem, RAG & TN & \cmark \\
TAME-O~\cite{hong2026tameo} & NeurIPS'26 & LT & Rec, Gen & Mem, RAG & TN & -- \\
VisualMem~\cite{nguyen2026personal} & NeurIPS'26 & LT & Rec, Gen & Mem, RAG & TN & \cmark \\
VRAgent-R1~\cite{chen2026vragent} & AAAI'26 & LT & Gen & ICL, Agent & TO(RL) & -- \\
PR-Calibrator~\cite{hong2027personatrust} & ICLR'27 & LT & Gen & Agent & TN & \cmark \\
SMILE~\cite{lang2027smile} & ICLR'27 & LT & Rec, Gen & Agent & TO(RL) & \cmark \\
VIMGer~\cite{lang2027vimg} & ICLR'27 & LT & IGen & ICL & TO(RL) & \cmark \\
\bottomrule
\end{tabular*}
\end{table*}

This subsection expands the two taxonomies of \Cref{sec:mechanisms}, of which the first locates where the personal signal enters the MLLM and the second records when gradient-based training occurs.
At the \emph{context level}, the signal enters through the model's ordinary input interface (text tokens and pixels) while the backbone remains frozen at injection time.
At the \emph{representation level}, it enters as injected continuous vectors, such as learned soft tokens, embeddings, or key-value states.
At the \emph{system level}, it is managed by machinery around the model, including memory managers and agentic orchestration.
\emph{Train-per-user} (recurrent optimization) reruns gradients for every enrolled user, concept, or update.
\emph{Train-once} (amortized alignment) uses one shared run to instill a personalization skill that transfers to unseen users.
\emph{Train-never} (training-free operation) lets no gradients flow anywhere between enrollment and answer.
\Cref{fig:mechanisms} presents the detailed taxonomy, while \Cref{fig:meth} provides a complementary schematic view of how the two perspectives relate.

The two coordinates govern different deployment properties, as the carrier determines what the user's data touches at inference time, and hence revocation and per-query cost, while the regime determines enrollment latency and backbone-access requirements (\Cref{sec:mech-analysis}).
Two boundary rules keep the classification discriminative. First, the pathways are \emph{composable interfaces, not rival paradigms}, since most systems stack mechanisms from several levels. A memory system, for instance, pairs a system-level write path with a context-level read path, and \Cref{tab:corpus} records the combination each system employs.
Second, we classify by the \emph{load-bearing} mechanisms of each method and deliberately exclude enabling plumbing.
A shared LoRA whose only role is to teach the backbone to consume injected embeddings is part of the training regime, not an additional pathway. Likewise, a fixed feed-forward chain of frozen tools (detector, retriever, VLM) is a pipeline, not an agent.

\subsection{Signal Pathways: Where the Personal Signal Enters the MLLM}

\label{sec:mech-pathways}

\subsubsection{Context Level: The Signal Enters Through the Input}
\label{sec:mech-ctx}
Context-level mechanisms deliver the personal signal through the ordinary input interface, as tokens in the prompt or pixels in the image.
At this level, the backbone requires no modification and, in principle, only black-box access.
The three sub-families differ in \emph{what} is placed into the context and \emph{how} it is selected.

\ding{182} \noindent \textbf{In-context injection.}
The simplest mechanism places raw signal (reference images, profile, or interaction history) directly in the context window.
At the single-concept and prefix scale, RePIC~\cite{oh2025repic} conditions captioning on in-context reference images, MM-R1~\cite{liang2026mmr} performs zero-shot personalized generation by reasoning over a single reference, and PVIT~\cite{pi2024personalized} defines a multimodal prefix (person image and introduction) that, after one fine-tune, accommodates new individuals purely in-context.
At longer horizons, CoViP~\cite{oh2026contextualized} interleaves multi-dialogue visual-textual history before the query, and evaluation benchmarks adopt the same direct-context protocol, with MMPB~\cite{kim2025mmpb} probing a concept after ten distractor turns and MyEgo~\cite{xiao2026ego} evaluating frozen models over egocentric frames.
The appeal lies in zero enrollment cost, instant revocation, and compatibility with closed-source models.
The cost is that context windows bound how much personal history fits and that, even within the window, models use personal context poorly.
ACB~\cite{xue2026personal} identifies a pronounced \emph{context-utilization gap}, MyEgo~\cite{xiao2026ego} finds gains decay with temporal distance, and MMPB~\cite{kim2025mmpb} shows identity consistency eroding across multi-turn dialogue.

\ding{183} \noindent \textbf{Visual prompting.}
Where in-context injection adds tokens, visual prompting renders grounding \emph{into the pixels} as highlights, boxes, marks, or crops that point the model at the user's instance.
VAP~\cite{lee2026bring} equips frozen vision-language-action models with top-down attention by detecting the personal object via open-vocabulary detection~\cite{liu2024groundingdino} and DINOv2~\cite{oquab2024dinov2} embedding matching against reference images, then overlaying a semi-transparent highlight and rewriting the instruction.
PeKit~\cite{seifi2026personalization} draws a colored bounding box around the matched instance and adds its name in text.
Both delegate identification to an external perception stack (detectors, segmenters~\cite{kirillov2023sam}, feature matchers), and the MLLM only consumes the annotated result.
MC-LLaVA~\cite{an2024mcllava} instead derives its own set-of-mark prompts~\cite{yang2023som} from reference features and concept tokens trained per user.

Because VAP and PeKit delegate identification to an external perception stack (\Cref{sec:mech-ctx}), they are training-free and model-agnostic, but their ceiling is tied to the external matcher.

\ding{184} \noindent \textbf{Retrieval-augmented personalization.}
Retrieval-augmented generation~\cite{lewis2020rag,huang2026ragsurvey} adapts to personalization, as query-relevant records are fetched from the store $\store$ and injected.
RAP~\cite{hao2025rap} established the remember, retrieve, generate pipeline over a key-value database of concept images and descriptions, with an open-world detector cropping query regions and a multimodal retriever pulling the top-$K$ entries.
Jarvis~\cite{xu2025jarvis} retrieves \emph{prefilled KV caches} of concept metadata and mined image patches for single-pass decoding, so its payload enters at the representation level.

R2P~\cite{das2025training} retrieves textual ``fingerprints'' (discriminative attributes extracted by the VLM) and reasons over them.
VPTT's VPRAG module~\cite{abdal2026vptt} shows that the read path alone can personalize closed generation backbones, as its training-free hierarchical retrieval over a persona's asset store composes results into a rewritten prompt for an off-the-shelf generator.
TAME~\cite{hong2026tameing} and PEARL~\cite{zheng2026pearl} are the read paths of their memories (\Cref{sec:mech-sys}).
What separates retrieval from in-context injection is the \emph{selection step over a persistent store} (top-$K$ or query-adaptive), so a mechanism that passes reference material wholesale is in-context injection.
What separates it from memory construction is that retrieval covers only the \emph{read} path, since a store populated manually or at enrollment (RAP, PeKit, R2P, Jarvis) involves no write mechanism, whereas automatic extraction, consolidation, or decay is a system-level contribution.

\subsubsection{Representation Level: The Signal Enters as Continuous Vectors}
\label{sec:mech-rep}
Representation-level mechanisms inject continuous vectors (learned tokens, embeddings, or KV states).

The dividing line is whether producing the representation requires \emph{per-concept gradient optimization}.

\ding{182} \textbf{Per-concept soft prompts.}
The earliest family learns a set of soft tokens per concept while the backbone stays frozen, the MLLM analogue of textual inversion in text-to-image generation~\cite{gal2023textualinversion}.
Yo'LLaVA~\cite{nguyen2024yollava} defines a learnable identifier plus $k$ latent tokens optimized from roughly five reference images.
A second wave transplants soft prompts into unified understanding-and-generation backbones~\cite{chameleonteam2024,xie2025showo}.
Yo'Chameleon~\cite{nguyen2025yochameleon} learns separate token sets for understanding and generation with a soft-positive strategy for few-shot image quality, whereas UniCTokens~\cite{an2026unictokens} learns \emph{unified} concept tokens under a three-stage curriculum in which understanding bootstraps generation. OmniPersona~\cite{zhong2026unified} allocates decoupled token subspaces per task to minimize interference and replays attribute knowledge across understanding, generation, and editing.

MyVLM~\cite{alaluf2024myvlm}, contemporaneous with Yo'LLaVA~\cite{nguyen2024yollava}, optimizes a single concept embedding appended to frozen visual features and gates it with an external per-concept recognition head.
MC-LLaVA~\cite{an2024mcllava} extends the Yo'LLaVA recipe to \emph{joint} multi-concept training, initializing concept tokens from segmentation-masked visual features.
The trade-off holds across variants, where minutes of optimization and storage per concept yield identity fidelity, but no cross-session update mechanism exists.

\ding{183} \textbf{Encoder-derived representations.}
The second family removes per-concept gradients, since a reusable function maps references to representations.
Ego~\cite{seifi2026ego} is training-free, exploiting the cross-attention to select the visual tokens that best represent the concept and injecting them as a soft prompt.
Online-PVLM~\cite{bai2025onlinepvlm} meta-trains an embedder (pooled ViT~\cite{dosovitskiy2021vit} features through an MLP, discriminated in hyperbolic space~\cite{khrulkov2020hyperbolic}) and produces concept embeddings at test time with zero gradients.
ICPT~\cite{li2026personalize} trains an adaptive projector that converts reference images into variable-length prompts, with geometric regularizers decoupling identity from transient context.

Beyond concepts, Drive-My-Way~\cite{wang2026drive} contrastively trains a profile encoder whose per-driver embedding conditions a driving policy and generalizes to held-out drivers, and LinkedOut~\cite{zhang2026linkedout} extracts cross-layer features from a frozen video-LLM into compact promptable item embeddings for recommendation.
DEPER~\cite{xue2026deper} encodes (image, description, attention-trajectory) triplets into a content-invariant subject embedding injected into a frozen backbone; the encoder trains once across subjects, and unseen subjects enroll from five support triplets, making the signal perceptual attention rather than concept identity or item semantics.
The boundary against soft prompts rests on a criterion, namely whether gradient descent occurs \emph{per concept}.
Encoder-derived methods trade identity fidelity for enrollment latency measured in milliseconds, the decisive property wherever concepts must be usable the moment they appear.

\subsubsection{System Level: The Signal Is Managed Around the Model}
\label{sec:mech-sys}
\ding{182} \textbf{Memory construction (write path).}
Memory construction, the \emph{write path}, covers mechanisms that extract, consolidate, update, and decay the store $\store$, almost always paired with a retrieval read path at the context level.
The lineage runs through text-only LLM memory~\cite{packer2023memgpt,zhong2024memorybank}, but the multimodal setting changes the problem. Visual evidence is ambiguous at write time, identity must be resolved across appearances, and concepts have visual \emph{states} that change.
TAME~\cite{hong2026tameing} maintains a state memory, which the MLLM edits with add, modify, and remove operations each turn, and a static personal memory, into which stabilized attributes are consolidated.
VisualMem~\cite{nguyen2026personal} defers uncertain images to a \emph{pending} state until dialogue resolves identity and ownership, a policy unique to multimodal evidence.

The systems in this family explore a striking diversity of write policies.
TAME-O~\cite{hong2026tameo} recasts long-context personalization as an open-set problem, in which the concept set is no longer predefined and users need not extend it by hand, and introduces a training-free, plug-and-play Concept Reconciliation Skill that lets the assistant register novel concepts on its own during prolonged interaction while preventing confusion with previously registered ones, so that it grasps more concepts over time and progressively refines its modeling of known ones.
PEARL~\cite{zheng2026pearl} handles streaming video with an on-the-fly concept memory and a continuously archived clip-embedding memory.
PersonaVLM~\cite{nie2026personavlm} proactively extracts typed memories (core, semantic, procedural, episodic) after every turn and maintains an exponentially updated personality vector.
GDP~\cite{ray2026gdp} keeps a weighted preference graph with confidence estimates and exponential temporal decay, while POLAR~\cite{lee2026personalizing} distills embodied interactions into an object-centric knowledge graph.
ACB~\cite{xue2026personal} runs recurring extract/merge cycles over egocentric context, where each cycle adds, confirms, revises, or retracts entries, producing a memory bank that refines itself as evidence accumulates.
EgoMemory~\cite{tang2026egomemory} grows a chronological object-centric bank indexing 165,795 object annotations by timestamp and appearance for query-time retrieval across months of footage.
In M$^2$A~\cite{feng2026m2a}, which illustrates how policies compose, an append-only raw log preserves ground truth beneath a consolidating semantic layer with evidence links, while a ChatAgent decides \emph{when} to persist and a MemoryManager deduplicates and verifies writes against the log.
PerTouch~\cite{chang2026pertouch} stores user-confirmed retouching parameters keyed by scene semantics and samples a scene-conditioned preference distribution for new images, broadening ``memory'' from symbolic facts to continuous control parameters.
The load-bearing distinction across these systems is \emph{append-only versus consolidating}, with user-populated stores (RAP, PeKit, Jarvis, R2P) shifting maintenance to the user and consolidating systems accepting the risk of wrong automatic writes in exchange for a user model that tracks change.
This distinction maps onto the failure modes of the two memory paths, where read-path errors manifest as retrieval misses (relevant facts exist but are not surfaced), while write-path errors corrupt or stale the user model, a failure that compounds silently across sessions.
The consolidating design is therefore the mechanism-level footprint of long-term personalization, trading read efficiency against ahead-of-time compression risk.

\ding{183} \textbf{Agentic orchestration.}
The second system-level family makes \emph{model-driven decisions at inference}, spanning multi-model collaboration, reflective verification, iterative memory search, and response calibration.
In multi-model collaboration, SLC~\cite{yang2025smalllarge} pairs a small model with a frozen large VLM that verifies concept cues through test-time self-questioning to suppress hallucinations~\cite{an2026hallucination}, SMILE~\cite{lang2027smile} avoids ahead-of-time memory compression by specializing a lightweight MLLM to browse raw long-term histories just-in-time and hand off a compact query-relevant context (roughly 2.6\% of the history on average) to a frozen large MLLM reasoner, and VRAgent-R1~\cite{chen2026vragent} splits item perception and user simulation across two agents.
For reflective retrieval and planning, R2P~\cite{das2025training} scores retrieved fingerprints by chain-of-thought reasoning~\cite{wei2022cot} and falls back to exhaustive comparison on disagreement, MEMENTO~\cite{kwon2026embodied} plans in a ReAct-style loop~\cite{yao2023react} over episodic memory, PersonaVLM~\cite{nie2026personavlm} interleaves thinking with timeline-scoped retrieval, and M$^2$A's MemoryManager~\cite{feng2026m2a} alternates semantic search with raw-log inspection until context is sufficient.

Interactive triage and feedback loops broaden this pattern.
ACB~\cite{xue2026personal} uses a two-call loop that triages a text view of memory before selectively inlining raw visual evidence, EgoMemory~\cite{tang2026egomemory} self-verifies inferred target descriptions before ranking, and ReasonRec~\cite{zhang2026reasonrec} delegates uncertain queries to classical recommenders based on self-assessed confidence.
On the output-control side, PerTouch~\cite{chang2026pertouch} runs a feedback-driven rethinking loop that inspects retouched images and resamples control parameters until the edit matches the instruction, while PR-Calibrator~\cite{hong2027personatrust} wraps personalization pipelines in an upfront query-evidence diagnosis layer and a post-generation verification pass against user history to govern abstention, transparent fallback, and conflict flagging.
Under the boundary rule, a fixed feed-forward chain of frozen tools (detector, retriever, VLM, as in RAP or PeKit) is a pipeline, not an agent. What qualifies is a decision the model makes at inference that changes the computation graph.

\subsection{Training Regimes: When the Personalization Ability Is Acquired}

\label{sec:mech-training}

The second taxonomy classifies methods by when gradient-based training takes place.
\label{app:mech-training}
The training-regime axis asks when gradient-based training occurs (\Cref{sec:mech-training}), and the answer determines enrollment latency, backbone-access requirements, and how a deployment scales.

\subsubsection{Train-per-user: Recurrent Optimization}
\label{sec:mech-tpu}
At one extreme, the cost of optimization recurs throughout deployment. Gradient descent must be re-run whenever a new user enrolls, a new concept is added, or an enrolled identity needs updating.
PVChat~\cite{shi2025pvchat} combines subject-specific prompt tokens with LoRA-based language-model adaptation~\cite{hu2022lora} and a ReLU-routed mixture-of-heads mechanism, using a progressive image-to-video training curriculum to capture both static identity attributes and dynamic subject-specific characteristics.
PRPG~\cite{sundaram2025personalized} fine-tunes a vision backbone per instance with contrastive objectives.

The soft-prompt lineage of \Cref{sec:mech-rep} (Yo'LLaVA, MyVLM, MC-LLaVA, Yo'Chameleon, UniCTokens, OmniPersona) spends minutes of gradient descent per concept.
Beyond soft prompts, PVChat~\cite{shi2025pvchat} follows an image-to-video curriculum over synthetically augmented data, and PRPG~\cite{sundaram2025personalized} uses its contrastive objectives to sculpt a personalized representation space.
The regime yields the strongest identity fidelity among current methods, which is why it persists where fidelity is paramount, notably personalized generation.
Its compounding costs include enrollment latency of minutes to hours, a dedicated artifact per user, no cross-session update short of retraining, and open-weight access as a precondition.

\subsubsection{Train-once: Amortized Alignment}
\label{sec:mech-tonce}
The intermediate regime pays for a single shared training run that instills a personalization \emph{skill}, exercised thereafter for arbitrary unseen users and concepts without further gradients.
Within this regime, reinforcement learning has recently become the fastest-growing recipe, imported from the reasoning-model lineage of Group Relative Policy Optimization (GRPO) and its descendants~\cite{shao2024deepseekmath,guo2025deepseekr1}.
What distinguishes its use for personalization is the design of \emph{verifiable, identity-aware reward ensembles}.
MM-R1~\cite{liang2026mmr} runs GRPO over a cross-modal chain-of-thought with subject-similarity (DreamSim~\cite{fu2023dreamsim}) and text-alignment (PickScore~\cite{kirstain2023pickapic}) rewards.

Among the many supervised instances, PVIT~\cite{pi2024personalized} fine-tunes once on a large synthesized corpus so that any new individual is handled in-context, and RAP~\cite{hao2025rap} trains once so the model reliably uses retrieved entries. SLC~\cite{yang2025smalllarge} meta-trains a small VLM into a bank of meta-concept adapters to which new concepts are matched without tuning, while Online-PVLM~\cite{bai2025onlinepvlm} meta-trains an embedder that thereafter produces concept representations in milliseconds. Beyond these, User-VLM~360~\cite{rahimi2025user} tunes in three shared stages (vision alignment to demographic profiles, instruction tuning, bias-mitigating preference optimization), and ReasonRec~\cite{zhang2026reasonrec} instruction-tunes recommendation as chain-of-thought VQA with calibrated uncertainty.
What is amortized is usually the ability to \emph{consume} a runtime carrier, whether an in-context prefix (PVIT), retrieved entries (RAP), or encoder outputs (Online-PVLM), which is why the regime composes freely with the pathway taxonomy.

\noindent \textbf{Reinforcement learning: the fastest-growing instrument of train-once.}
RePIC~\cite{oh2025repic} post-trains with three signals, namely object consistency (does the subject reappear), visual localization (IoU), and identity consistency (name inclusion in captions).
Sync-R1~\cite{shen2026unisynergy} optimizes an understand-then-generate loop with ensemble rewards combining text fidelity, image-text alignment, and identity similarity scored by DINOv2 features and face recognition~\cite{oquab2024dinov2,deng2019arcface}. Notably, it hardens a train-per-user carrier (per-concept tokens) with shared RL alignment, showing that the regimes hybridize.
User-VLM~360~\cite{rahimi2025user} takes a distinct path, applying Direct Preference Optimization (DPO)~\cite{rafailov2023dpo} not for capability but for bias mitigation, where paired responses are constructed so that alignment steers the model away from demographic stereotypes while preserving personalization quality.

CoViP~\cite{oh2026contextualized} applies GSPO~\cite{zheng2025gspo} to a personalized-captioning proxy task with recognition-F1 and contrastive retrieval rewards, Drive-My-Way~\cite{wang2026drive} aligns a driving policy with style-conditioned safety, efficiency, and comfort rewards, and PersonaVLM~\cite{nie2026personavlm} scores responses with the product of LLM-judged accuracy and reasoning consistency.
In long-term multimodal workflows, RL also optimizes multi-stage filtering and generation pipelines: SMILE~\cite{lang2027smile} follows Persona-to-Context chain-of-thought SFT with GRPO-based Context Handoff Policy Optimization, combining a recall-biased location reward (with over-selection penalties) and a frozen-L-MLLM handoff reward so the distiller transfers zero-shot to unseen users and stronger reasoners; VIMGer~\cite{lang2027vimg} pairs reasoning-oriented SFT with GRPO-based policy optimization over a unified model using history-filtering F1, visual-specification coverage, and image-realization rewards.
Three observations generalize. First, rewards converge on ensembles of verifiable signals (similarity scorers, IoU, string checks, next-click accuracy) rather than learned reward models~\cite{ouyang2022instructgpt}. A typical ensemble combines two to four scorers checkable without human annotation, such as DreamSim or DINOv2 for visual identity, PickScore or CLIP-T~\cite{radford2021clip} for text alignment, face-recognition similarity for human subjects, and string inclusion for identifier recall, exploiting the decomposability of identity preservation.
Second, this reliance on automated scorers creates a structural coupling, in which metrics that evaluation benchmarks report (\Cref{app:eval-metrics}) reappear verbatim as training rewards, risking overfitting when training and evaluation share the same scorer unless reward and evaluation judges are decoupled.
Third, RL recipes subsume their cold-start SFT, so an SFT stage that initializes GRPO is part of the RL recipe, not an independent regime membership.

\noindent \textbf{The data problem behind both training regimes.}
Wherever gradients flow, training is bounded by a data scarcity problem, because users supply a handful of positives, and naturally occurring hard negatives (visually similar instances of the same category) are scarce.
The purest response is CaT (Concept-as-Tree)~\cite{an2025concept}, which represents a concept as an attribute tree whose edits drive diffusion-based~\cite{rombach2022ldm} generation of positives and easy/hard negatives, filtered by a perturbation-based concept-specificity score, and demonstrates that data quality control, not raw volume, determines gains for per-concept baselines.
PVIT~\cite{pi2024personalized} builds its corpus with a three-phase autonomous pipeline (visual concept curation, dual-level text extraction, LLM-generated QA including adversarial identity mappings), while PVChat~\cite{shi2025pvchat} expands a single reference video via identity-preserving synthesis and retrieves hard negatives from video corpora. MM-R1~\cite{liang2026mmr} auto-builds a cross-modal chain-of-thought dataset with a generation-model data engine, and RAP~\cite{hao2025rap} synthesizes annotated data with novel-view synthesis and noise-concept injection. Finally, PRPG~\cite{sundaram2025personalized} uses a subject-driven generator~\cite{ruiz2023dreambooth} as the teacher for contrastive representation learning that transfers to classification, retrieval, detection, and segmentation. %
Across these systems, synthesis pipelines are not preprocessing details, since ablations attribute the personalization skill to the data's identity-preserving positives and adversarial negatives.

\subsubsection{Train-never: Training-Free Operation}
\label{sec:mech-tnever}
At the opposite extreme, no gradients flow through any model component between enrollment and answer.
Ego~\cite{seifi2026ego} repurposes cross-attention as a zero-gradient concept encoder, while VAP~\cite{lee2026bring} delegates identification to a frozen perception stack and re-renders the observation.

Beyond Ego and VAP (\Cref{sec:mech-tnever}), PeKit~\cite{seifi2026personalization} builds a per-user store from the patch-level features of frozen vision experts and reads it back through visual prompting, and R2P~\cite{das2025training} lets the frozen VLM extract textual fingerprints of each concept and reason over them at query time.
The regime covers memory systems, as TAME~\cite{hong2026tameing}, TAME-O~\cite{hong2026tameo}, and PEARL~\cite{zheng2026pearl} write and read their memories with the frozen MLLM itself as the operator.
The regime's appeal is a matter of deployment, since it is the only regime compatible with closed-source backbones, enrollment is instant, and revocation is file deletion.
Its ceiling is set by the frozen components it composes, so identification quality is bounded by external matchers, and no amount of accumulated user data improves the backbone itself.

\noindent \textbf{The migration.}
The field is migrating from train-per-user toward train-once and train-never, driven by enrollment latency, the impossibility of fine-tuning closed-source backbones, and the need to scale beyond a handful of concepts.
In \Cref{tab:corpus}, all three systems dated 2024 train per user, whereas only a minority of those dated 2026--2027 do.
Per-user optimization survives where identity fidelity is paramount, notably personalized generation.
The regimes complement each other, because train-once produces backbones that follow personalization instructions, while train-never stacks wrap whatever backbone is available, and systems combine both, as PersonaVLM's RL-aligned backbone operates a gradient-free memory loop~\cite{nie2026personavlm}.

\subsection{Cross-Cutting Observations}

\label{sec:mech-synthesis}

Three observations cut across the two taxonomies.
\textbf{First}, the field is migrating from train-per-user toward train-once and train-never, driven by enrollment latency and closed-source backbones.
\textbf{Second}, methods in every family increasingly reason before generating.
\textbf{Third}, the target largely determines the mechanism stack, as static one-shot binding favors the representation level, bounded context the context level, and growing histories the system level.
The inventory is provided in Table~\ref{tab:corpus}.

\subsection{Deployment Trade-offs and Mechanism Combinations}
\label{sec:mech-analysis}

\noindent \textbf{Reasoning as connective tissue.}
A pattern recurs across families without constituting a level, in which systems reason before generating.
MM-R1's cross-modal chain-of-thought, Sync-R1's understand-then-generate loop, OmniPersona's knowledge replay, CoViP's caption-augmented generation, R2P's verification chains, SLC's reflection, and EgoMemory's reflective retrieval interpose an explicit reasoning step between the signal and the output.
Personalization, on this evidence, is becoming less a representation problem and more an inference-time reasoning problem, consistent with the shift toward RL-trained reasoning models~\cite{guo2025deepseekr1}.

\noindent \textbf{Where the signal lives determines what the system can promise.}
The pathways and regimes differ in properties beyond accuracy.
Enrollment latency runs from zero (in-context), through milliseconds (encoder-derived), to minutes (soft prompts) and hours (per-subject fine-tuning), while backbone access requirements run the opposite direction. Both training regimes presuppose weight access at training time, whereas train-never stacks operate under black-box access, which is why they dominate work targeting proprietary models~\cite{seifi2026personalization}.
Inference-time cost follows a third pattern, in which context-level injection is cheap but grows linearly with history, system-level loops incur multiple LLM calls per answer~\cite{feng2026m2a}, and representation-level methods amortize cost at enrollment.
Hybrid small--large designs offer a middle ground on cost and model access by keeping the large reasoner frozen and feeding it only a compact handoff from a lightweight trained distiller, enabling test-time scaling across stronger backbones without retraining.

\noindent \textbf{Characteristic mechanism stacks.}
Mechanisms combine in recurring patterns visible in \Cref{tab:corpus}, including soft prompts hardened by shared RL (Sync-R1), memory write paired with retrieval read and agentic control (PersonaVLM, ACB, MEMENTO), train-once SFT fueled by data synthesis (PVIT, RAP), and in-context injection aligned by RL (RePIC, CoViP, MM-R1, VIMGer).
The personalization target of \Cref{sec:targets} also largely determines which stack is chosen, as static one-shot concept binding favors the representation level, bounded context packages the context level, and growing interaction histories the system level.
This regularity confirms that targets form the field's primary organizing axis, with mechanism choice a downstream consequence.

\section{Applications}\label{sec:applications}

Most personalization research develops general-purpose techniques evaluated on assistant-style workloads without committing to a deployment vertical.  A minority of systems are built \emph{around} a specific application, where the need for personalization is most direct, since a deployed system serves one particular person and not an average user.  They cluster in four verticals, each with its own reason to personalize.
In \textbf{personalized driving}, drivers differ in how they accelerate, brake, and yield, so a planner should follow the style of its own driver~\cite{wang2026drive}.
In \textbf{MLLM-driven recommendation}, a good suggestion depends on a long history of watched or purchased items, which the MLLM uses either to simulate the user~\cite{chen2026vragent} or to recommend items itself~\cite{zhang2026reasonrec}.
In \textbf{embodied intelligence}, a household robot helps only if it acts on the user's own belongings, such as fetching the user's mug instead of a similar one~\cite{lee2026bring,kwon2026embodied}.
In \textbf{wearable interactive devices}, smart glasses see what the user sees all day, so an assistant can remember the user's people, objects, and places without asking the user to label them~\cite{xue2026personal,tang2026egomemory}.
All four verticals reuse the methods of \Cref{sec:mechanisms}, and what is specific to each is the personal signal it works from, such as driving logs or egocentric video, and the way it is evaluated, since a driving planner or a household robot is judged by what it does and not by the text it generates.
Details of each vertical are provided in the following subsections.
This section reviews the four application verticals named in \Cref{sec:applications}, namely personalized driving, MLLM-driven recommendation, embodied intelligence, and wearable interactive devices, through the motivation, personal signal, and evaluation setup of each.

\subsection{Driving: Behavioral Signals and Closed-Loop Evaluation}\label{app:applications}
\label{sec:app-driving}

Driving is a stress test for personalization because the signal is neither an enrolled object nor a stated preference but a \emph{behavioral style}, that is, how a driver accelerates, brakes, merges, and yields.  The system, Drive-My-Way~\cite{wang2026drive}, learns a per-driver preference embedding via a profile encoder trained contrastively against route and behavior encoders over data from thirty real drivers, then conditions a vision-language-action planning policy on that embedding while natural-language instructions supply short-term intent.  The instruction pathway is aligned with style-aware safety, efficiency, and comfort rewards through reinforcement learning.  Evaluation is fully closed-loop in CARLA~\cite{dosovitskiy2017carla} on Bench2Drive~\cite{jia2024bench2drive} and includes a user study in which generated behaviors are recognizable as the source driver's style.

Within the taxonomy of \Cref{sec:targets}, this work is instructive because it straddles two personalization targets. The driver's style is distilled from a continuously accumulated log of driving trajectories, which is long-term personalization, while mid-drive natural-language instructions supply a bounded context that must be honored within the current episode, which is contextualized personalization.

\subsection{Recommendation: User Simulation and Ranking Systems}

Recommendation is the oldest personalization problem in computing~\cite{liu2025multimodalrec}, and MLLMs enter it from two directions.  In the first direction, which treats the MLLM as a \emph{user model}, VRAgent-R1~\cite{chen2026vragent} pairs a frozen item-perception agent, which converts videos into item semantics, with a user-simulation agent trained by reinforcement learning against verifiable next-click rewards so that simulated preference judgments align with user decisions.  In the second direction, which treats the MLLM as the \emph{recommender itself}, ReasonRec~\cite{zhang2026reasonrec} reformulates sequential recommendation, click-through prediction, and explanation as chain-of-thought visual question answering inside an Observe\,/\,Deliberate\,/\,Act loop and delegates uncertain queries to classical recommenders, trading accuracy against latency.  LinkedOut~\cite{zhang2026linkedout} addresses the latency constraint at the representation level, extracting world-knowledge-aware item embeddings from intermediate layers of a frozen video LLM offline so that serving-time ranking never invokes autoregressive decoding.  On the data side, MUSE~\cite{wang2025muse} contributes seven thousand simulated multimodal conversational-recommendation dialogues grounded in scenario-derived user profiles.

Collectively, these systems stress aspects that assistant-centric personalization largely ignores, namely interaction histories at a scale characteristic of long-term personalization (thousands of items, not a handful of reference photos), strict inference budgets, and metrics tied to user decisions instead of judge models.

\subsection{Embodied Agents: Grounding, Routines, and Social Interaction}
\label{sec:app-embodied}

Embodied agents make personalization physical, since the deliverable is not a caption but an action performed on \emph{this user's} objects, in \emph{this user's} home, according to \emph{this user's} conventions.  The vertical predates MLLMs, as TidyBot~\cite{wu2023tidybot} showed that an LLM can summarize a handful of example placements into generalizable put-away rules for a real cleanup robot.  MLLM-era systems have since deepened what ``personal'' means for a robot across three layers of the problem.
The first layer is \emph{instance grounding}, because an instruction such as ``bring my cup'' fails unless the policy distinguishes the user's mug from visually similar look-alikes.  VAP~\cite{lee2026bring} solves this without touching policy weights, matching enrolled references against the scene with open-vocabulary detection and DINOv2 features and repainting the observation with a highlight over the correct instance. Its paired simulation and real-robot tabletop suites make the correct-object manipulation rate the metric of record.
The second layer is \emph{personal semantics and routines}, where MEMENTO~\cite{kwon2026embodied} evaluates household rearrangement in which success requires recalling object meaning that exists only in the user's history (ownership, habitual placement) and finds that agents handling single memories break down when two must be combined. POLAR~\cite{lee2026personalizing}, in turn, distills long-term embodied interactions into an object-centric knowledge graph so that task planning respects preferences accumulated over weeks and never stated in the prompt.
The third layer is \emph{social embodiment}, where User-VLM~360~\cite{rahimi2025user} personalizes face-to-face interaction on a Pepper robot, conditioning responses on the visually inferred profile of the interlocutor in real time while mitigating demographic bias.  Personalized driving (\Cref{sec:app-driving}) is the same problem at vehicle scale, where a behavioral style learned from logs conditions a closed-loop policy.
Two structural features recur across the layers. First, the personalization signal accumulates passively through embodiment over long-term interaction instead of arriving as an enrolled reference set.  Second, evaluation must be closed-loop, scoring whether the \emph{right} instance was acted upon and whether recalled semantics survived into the executed plan, not the quality of generated text.

\subsection{Wearables: Egocentric Streams and Persistent Memory}
\label{sec:app-wearable}

Smart glasses and other always-on wearables invert the data economics of personalization. Instead of a handful of curated reference images, the device passively captures an unbounded egocentric stream in which the user's people, objects, places, and routines recur under natural variation.  Large egocentric corpora, including Ego4D~\cite{grauman2022ego4d}, EgoLife~\cite{yang2025egolife}, and the Aria glasses recordings~\cite{lv2024aria}, supply the raw material, and a rapidly consolidating line of work treats the stream itself as the personal signal.
ACB~\cite{xue2026personal} formalizes \emph{personal visual context learning}, in which recurring entities are distilled from egocentric observation into a self-refining memory bank through recurring extract/merge cycles, and grounded queries about ``my things'' are answered through a triage-then-inspect loop. Its accompanying benchmark documents a persistent gap between \emph{having} visual context and \emph{using} it.
EgoMemory~\cite{tang2026egomemory} makes the longitudinal dimension concrete, indexing 165,795 object annotations by timestamp and appearance so that a months-old encounter with a specific item remains retrievable, while MyEgo~\cite{xiao2026ego} probes the same setting diagnostically and finds frontier models trailing humans by 40 to 50 points on ``my things / my activities / my past'' questions, with the value of provided evidence decaying with temporal distance.
PEARL~\cite{zheng2026pearl} addresses the interactive half, where a concept registered mid-stream on a streaming feed must be usable seconds later, which forces memory writes, consolidation, and retrieval to run concurrently with the stream, leaving no room for an offline enrollment phase.
Recently, ATM-Bench~\cite{mei2026according} extends the wearable premise to the user's digital archive, four years of one person's emails, photos, and videos, and shows that referential questions over such an archive demand multi-source evidence aggregation that current systems fail (\Cref{sec:eval-pitfalls}).
Among the vertical's distinctive constraints, enrollment must be implicit, since no user will label every object they own, and identity must be resolved across appearances, viewpoints, and years. Compute budgets are on-device or near-device, and the captured data is privacy-sensitive, giving the trustworthiness concerns of \Cref{sec:challenge-trust} their sharpest form.

\subsection{Additional Deployment Contexts}

Several verticals shape the field without yet owning system papers.  Smart-healthcare and smart-home motivate identity-aware video understanding in PVChat~\cite{shi2025pvchat}, whose evaluation includes footage, and personalized creation surfaces through PerTouch~\cite{chang2026pertouch}, whose scene-aware memory carries a user's retouching preferences across sessions, though broader creation tooling remains an open challenge (\Cref{sec:challenge-tasks}).
Dedicated verticals are few partly because the general mechanisms discussed in \Cref{sec:mechanisms} transfer, as retrieval, soft prompts, and memory systems are domain-agnostic by design.  What does \emph{not} transfer is the signal interface and the evaluation harness.  Driving logs, purchase histories, egocentric streams, and household interaction traces each demand bespoke user-signal encoders and bespoke, closed-loop, evaluation infrastructure, which is where the vertical papers concentrate their contributions.  Application-specific work is likely to grow along the axis of signal engineering and evaluation, not by reinventing injection mechanisms. %

\section{Evaluation of MLLM Personalization}
\label{sec:evaluation}

Evaluation in MLLM personalization is fragmented. Each personalization target (\Cref{sec:targets}) and each capability (\Cref{sec:capabilities}) demands its own inputs, ground truth, and often its own simulation environment, so the field has produced many benchmarks and has yet to converge on shared infrastructure.
The landscape divides along a structural boundary. \emph{Concept-centric} benchmarks enroll a specific entity and probe whether the model knows it, while \emph{user-centric} benchmarks supply a long, noisy record (a persona description, a multi-session dialogue, or an egocentric stream) and probe whether the model knows the \emph{user}.
\Cref{tab:benchmarks-concept,tab:benchmarks-user} consolidate 40 suites.

On the \textbf{concept-centric side}, an initial wave established the protocol, in which a concept is enrolled from a handful of references and the model is probed for recognition and generation on held-out views. Yo'LLaVA covers 40 subjects~\cite{nguyen2024yollava}, and MyVLM covers 45 concepts with human-written captions~\cite{alaluf2024myvlm}. LCMP extends this side to long-term personalization, testing whether models track the changing \emph{states} of known concepts across a dialogue~\cite{hong2026tameing}. The \textbf{user-centric side} is younger and structurally different, because the personalization input is a long, heterogeneous record instead of a clean reference set. Persona-MME probes long-term dialogue personalization across seven aspects under 32K- and 128K-token histories~\cite{nie2026personavlm}. To test personalization over ultra-long multimodal histories, SMILE introduces LongPersona-MME~\cite{lang2027smile}. It doubles Persona-MME's largest evaluation window from 128K to 256K tokens while retaining the same question types and scoring protocol. Each user history spans an average of 72 sessions, 577 turns, and 76 images. ATM-Bench builds on roughly four years of one person's real emails, photos, and videos, and its questions require multi-source evidence and conflict resolution~\cite{mei2026according}.

\begin{table*}[!t]
\caption{Benchmarks for \emph{concept-centric} personalization, which enroll a specific entity from reference material (\Cref{sec:targets}). Task: Rec = recognition, Grnd = grounding, Cap = captioning, Dial = dialogue, IGen/IEdit = image generation/editing, Act = embodied action, Retr = retrieval, RecSys = recommendation. Modality: Img = image, Vid = video, EgoVid = egocentric video, StrVid = streaming video, Dial = multimodal dialogue, Txt = text, Sim = simulation. Metrics list the primary evaluation measures reported by each benchmark.}
\label{tab:benchmarks-concept}
\centering
\scriptsize
\setlength{\tabcolsep}{3pt}
\begin{tabular*}{\textwidth}{@{\extracolsep{\fill}}L{1.86in}L{0.77in}L{0.65in}L{1.16in}L{1.52in}@{}}
\toprule
Benchmark & Task & Modality & Metrics & Scale \\
\midrule
\multicolumn{5}{l}{\emph{Target: Static one-shot personalization}}\\
\midrule
GDP Personal Dataset~\cite{ray2026gdp} & Rec & Img & Positive Acc, Negative Acc, Weighted Acc & 42 users; 5-10 images each \\
MC-LLaVA dataset~\cite{an2024mcllava} & Rec, Grnd, Cap, VQA & Img, Txt & Accuracy, BLEU, Recall & 50 multi-concept scenarios; \textasciitilde{}2K images; 16.7K QA pairs \\
MyVLM eval set~\cite{alaluf2024myvlm} & Rec, Cap & Img, Txt & Recall, CLIP-Score, Sent Sim & 45 concepts; 680+ image-caption pairs \\
OmniPBench~\cite{zhong2026unified} & Rec, VQA, IGen, IEdit & Img, Txt & Recall, BLEU, GPT-score, SEMA-C, QUAL-I & 20 concepts; 5 edit types \\
OP-Eval~\cite{bai2025onlinepvlm} & Rec, VQA, Cap & Img & Accuracy, Recall, Text Sim & 1,292 concepts; \textasciitilde{}3K images; \textasciitilde{}30K test instances \\
P-Bench~\cite{pi2024personalized} & Rec, VQA, Cap & Img, Txt & Accuracy, LongCLIP, Reject Rate & 1,015 QA instances \\
Personalized-SIMPLER / Personalized-VLABench / Real-World Tabletop~\cite{lee2026bring} & Act & Sim, Img & Success Rate, CMR & 2,031 simulated + 160 real-robot episodes \\
PerVA~\cite{das2025training} & Rec, Cap & Img & Pos Acc, Neg Acc, Weighted Acc & 329 concepts; \textasciitilde{}67K images \\
PODS / DeepFashion2-4P / DogFaceNet-4P~\cite{sundaram2025personalized} & Rec, Retr, Grnd & Img & PR-AUC, NDCG, AP, F1 & 100 objects / 169 shirts / 80 dogs \\
PVChat eval set~\cite{shi2025pvchat} & Rec, VQA & Vid & Accuracy, BLEU, BERTScore & 25 characters; 2,304 videos; 30K+ QA pairs \\
This-Is-My-Img~\cite{seifi2026personalization} & Rec, VQA & Img, Vid & Precision, Pos Acc, Neg Acc, Weighted Acc & 14 categories; \textasciitilde{}2.3K images; 267 video QA pairs \\
UnifyBench~\cite{an2026unictokens} & Rec, VQA, IGen & Img, Txt & Recall, BLEU, CLIP, DINO, GPT-score & 20 concepts; 10-15 images each \\
UnifyBench++~\cite{shen2026unisynergy} & Rec, VQA, IGen & Img, Txt & Recall, BLEU, CLIP, DINO, GPT-score & 20 inherited concepts \\
Yo'LLaVA eval set~\cite{nguyen2024yollava} & Rec, VQA & Img, Txt & Accuracy & 40 subjects; \textasciitilde{}13.7K test images; 571 QA pairs \\
Yo'LLaVA++ / MC-LLaVA++~\cite{xu2025jarvis} & VQA & Txt & Accuracy & 40/118 concepts; 480/1,416 QA pairs \\
\midrule
\multicolumn{5}{l}{\emph{Target: Contextualized personalization over enrolled concepts}}\\
\midrule
MMPB~\cite{kim2025mmpb} & Rec, VQA & Img, Txt, Dial & Accuracy & 111 concepts; 10,017 image-query pairs \\
\midrule
\multicolumn{5}{l}{\emph{Target: Long-term personalization over enrolled concepts}}\\
\midrule
LCMP~\cite{hong2026tameing} & Rec, VQA & Img, Dial, Txt & ACC-C, ACC-F, SPR-L, SPR-S & 30 concepts; 420 dialogues; 420 questions \\
PEARL-Bench~\cite{zheng2026pearl} & Rec, VQA & StrVid & Accuracy & 132 videos; 2,173 QA pairs \\
\bottomrule
\end{tabular*}
\end{table*}

\begin{table*}[!t]
\caption{Benchmarks for \emph{user-centric} personalization, which supply a long, heterogeneous personal record in place of an enrolled reference set (contextualized and long-term targets, \Cref{sec:targets}). Legend as in \Cref{tab:benchmarks-concept}.}
\label{tab:benchmarks-user}
\centering
\scriptsize
\setlength{\tabcolsep}{3pt}
\begin{tabular*}{\textwidth}{@{\extracolsep{\fill}}L{1.86in}L{0.77in}L{0.65in}L{1.16in}L{1.52in}@{}}
\toprule
Benchmark & Task & Modality & Metrics & Scale \\
\midrule
\multicolumn{5}{l}{\emph{Target: Contextualized personalization}}\\
\midrule
Bias Evaluation Set (BiasVision-DPO)~\cite{rahimi2025user} & Dial & Img, Txt & Precision, Recall, F1 & 100 evaluation entries \\
CoViP diagnostics (LSD / LAR / ITR)~\cite{oh2026contextualized} & Retr, VQA & Img, Dial, Txt & Word-F1, LLM-Match, Trigger-Rate & 50 identities; 500 multi-dialogue contexts \\
CoViP-Cap (CapEval-QAs)~\cite{oh2026contextualized} & Cap & Img, Dial, Txt & Acc+, Acc- & 188 identities; 1.3K test instances \\
ElderlyTech-VQA Bench~\cite{rahimi2025user} & VQA & Img, Txt & ROUGE-1, BERTScore & 144 image-QA triplets \\
Face Task Bench~\cite{rahimi2025user} & Rec & Img, Txt & Precision, Recall, F1 & 6 tasks; 1,200 entries \\
MUSE~\cite{wang2025muse} & RecSys, Dial & Img, Dial & Recall@10/20, MRR@10, NDCG & 7K conversations; 83K utterances; 13.7K items \\
MyEgo~\cite{xiao2026ego} & VQA, Rec & EgoVid & Accuracy, MatchScore & 541 videos (avg 9.2 min); 5,012 QA pairs \\
Personal-VCL-Bench~\cite{xue2026personal} & Rec, Grnd, VQA & Img, EgoVid & Accuracy, Acc@IoU0.5 & 7 tasks; 2,255 context-query instances \\
User-VQA Bench~\cite{rahimi2025user} & VQA & Img, Txt & ROUGE-1, BERTScore & 500 held-out QA samples \\
VPTT-Bench~\cite{abdal2026vptt} & IGen, IEdit & Txt, Img & VPTT Score, VLM judge, Human rating & 10,000 personas; 1,000 rendered galleries; 120K evaluations \\
\midrule
\multicolumn{5}{l}{\emph{Target: Long-term personalization}}\\
\midrule
ATM-Bench / ATM-Bench-Hard~\cite{mei2026according} & VQA, Retr & Img, Vid, Txt & QS, R@10, Joint@10 & \textasciitilde{}4 years of personal memory (\textasciitilde{}11K items); 1,038 QA pairs \\
EgoMemory~\cite{tang2026egomemory} & Retr & EgoVid & mR@1, mR@2, mR@3 & 45 participants; 245 videos; 639 queries \\
GDP PQA Dataset~\cite{ray2026gdp} & VQA & Img, Dial, Txt & Consistency, Update, Weighted Acc & 835 preference QA pairs \\
LongMP-Bench~\cite{li2026longmp} & VQA, Rec, Dial & Img, Dial, Txt & Accuracy, LLM-Score, BLEU-3 & 150 users; avg 14 sessions and 153 turns each \\
LongPersona-MME~\cite{lang2027smile} & VQA, Dial & Img, Dial, Txt & Accuracy & 256K context window; 50 personas; 621 MCQs; 124 alignment pairs \\
M2A eval set~\cite{feng2026m2a} & VQA & Dial, Img, Txt & Accuracy & 10 conversations; avg 621 turns; 214 images \\
MEMENTO~\cite{kwon2026embodied} & Act & Sim, Txt & PC, SR & 438 episodes; 12 scenes \\
Persona-MME~\cite{nie2026personavlm} & VQA, Dial & Img, Dial, Txt & Accuracy, Win-Rate & 200 personas; 2,000+ evaluation cases \\
Personalized Driving Dataset (PDD)~\cite{wang2026drive} & Act & EgoVid, Sim, Txt & AS, Ratings, DS & 30 drivers; 20 routes; 4 scenario types \\
PersonaTrust~\cite{hong2027personatrust} & VQA, Dial & Img, Dial, Txt & ACC, F/P/A-ACC, PCA-ACC, GFP, FT & 150 personas + 44 concepts; 1,682 questions (3,298 instances) \\
VIMG-Bench~\cite{lang2027vimg} & IGen & Img, Dial, Txt & VScore-P, VScore-S & 100 users; 6 domains (30 subdomains); 3K T2I requests; 168K history/user \\
VisualMem eval set~\cite{nguyen2026personal} & Rec, VQA & Img, Dial, Txt & Accuracy & 10 personas; 1,717 events; 696 questions \\
\bottomrule
\end{tabular*}
\end{table*}

\subsection{Detailed Benchmark Coverage}\label{app:evaluation}
\label{app:eval-landscape}
The suites of Yo'LLaVA and MyVLM (\Cref{sec:evaluation}) proved easy to saturate, so a second wave scaled up. MC-LLaVA introduced multi-concept scenes~\cite{an2024mcllava}, MMPB expanded to 111 concepts and over 10,000 pairs with consistency probes~\cite{kim2025mmpb}, and OP-Eval reached 1,292 concepts to stress online enrollment~\cite{bai2025onlinepvlm}.
A third wave diversified the \emph{setting}, as when PEARL-Bench moves personalization into streaming video with mid-stream concept registration~\cite{zheng2026pearl}.
Unified models brought unified benchmarks, among which UnifyBench scores concept understanding and generation~\cite{an2026unictokens}, UnifyBench++ adds denser prompts and held-out user facts~\cite{shen2026unisynergy}, and OmniPBench introduces personalized editing with cross-task protocols~\cite{zhong2026unified}.
At the far end of the capability axis, embodied benchmarks test whether the right \emph{instance} is acted upon. VAP contributes paired simulation and real-robot tabletop suites~\cite{lee2026bring}, and MEMENTO evaluates memory-conditioned rearrangement~\cite{kwon2026embodied}.

On the user-centric side, suites branch across four complementary dimensions.
For evolving persona understanding and preference dynamics, LongMP-Bench tracks multi-session persona shifts and abstention~\cite{li2026longmp}, VisualMem isolates personal facts conveyed exclusively through images~\cite{nguyen2026personal}, CoViP diagnoses spatial and temporal recall of where or when an item was last seen~\cite{oh2026contextualized}, and GDP pairs consistency with prior preferences against uptake of new ones~\cite{ray2026gdp}.
For trustworthiness, PersonaTrust~\cite{hong2027personatrust} spans both user-centric (U-Bench, 150 personas) and concept-centric (C-Bench, 44 concepts) histories, testing open-ended responses across four question types, namely Persona-Independent (PIQ), Exclusive Persona (EPQ), Generalizable Persona (GPQ), and premise-conflicting Never-answerable (NQ), under controllable Full, Partial, and None evidence availability.
For personalized visual generation, VPTT-Bench~\cite{abdal2026vptt} shifts evaluation from identity fidelity to perceptual indistinguishability across 10,000 personas and 1,000 rendered galleries, while VIMG-Bench~\cite{lang2027vimg} probes long-term personalized visual imagination across 100 users, six domains (30 subdomains), and a three-level preference hierarchy (global, domain, and sub-domain) under Target Subject Only and Partial Preference Specification settings.
Finally, egocentric suites push into lifelong video, where MyEgo asks possessive questions over first-person recordings~\cite{xiao2026ego}, EgoMemory evaluates episodic retrieval over a user's archive~\cite{tang2026egomemory}, and Personal-VCL-Bench spans persons, objects, and behaviors~\cite{xue2026personal}.
\subsection{Dataset Construction and Data Provenance}
\label{app:eval-construction}\label{sec:eval-construction}

Behind the benchmark tables lie three construction strategies with distinct realism, scale, and privacy trade-offs.

\noindent \textbf{Repurposed public corpora.} The most common strategy adopts existing footage and re-annotates it around invented ``personal'' entities, such as movie and animation frames for MC-LLaVA~\cite{an2024mcllava}, anime and reality-show video for PEARL-Bench~\cite{zheng2026pearl}, TV-drama keyframes for GDP~\cite{ray2026gdp}, and re-identification data re-split into personal concepts for PerVA~\cite{das2025training}. Among egocentric benchmarks, which derive from Ego4D~\cite{grauman2022ego4d} and EgoLife~\cite{yang2025egolife}, EgoMemory enriches Ego4D with 165,795 user-specific object annotations across 245 videos from 45 participants~\cite{tang2026egomemory}, MyEgo draws on both corpora~\cite{xiao2026ego}, and Personal-VCL-Bench repurposes Ego4D-VQ~\cite{xue2026personal}. This strategy scales and sidesteps privacy, but the ``personal'' concepts are borrowed identities.

\noindent \textbf{Synthesized personas and histories.} Benchmarks that need long histories, most of them user-centric, tend to simulate them, as in Persona-MME, which builds personas from trait inventories and synthesizes multimodal dialogues with a strong MLLM~\cite{nie2026personavlm}, and VisualMem, which generates persona timelines with reference-conditioned image generation~\cite{nguyen2026personal}. LongPersona-MME~\cite{lang2027smile} simulates about seven months of interactions for each of 50 new personas and filters out questions that a model can reliably answer from the profile alone. LongMP-Bench and LCMP couple LLM-generated dialogues with human refinement~\cite{li2026longmp,hong2026tameing}, and CoViP injects target facts into VLM-generated dialogues~\cite{oh2026contextualized}. M$^2$A splices GPT-4-generated sub-sessions into LoCoMo~\cite{maharana2024locomo} conversations with timestamp interpolation~\cite{feng2026m2a}, and MUSE simulates 7K multimodal shopping conversations via a multi-agent pipeline~\cite{wang2025muse}. More recent suites push synthesis, to the point that VPTT-Bench's personas are wholly LLM-written, with an open model expanding PersonaHub~\cite{ge2024personahub} seeds into demographics, visual-element libraries, and thirty attribute-rich captions each~\cite{abdal2026vptt}. Synthesis gives control at the cost of distributional realism and circularity, since dialogues inherit the phrasing conventions, topic distributions, and turn structure of the generator, so a model evaluated on GPT-4-generated histories may perform well partly because it shares latent priors with the data author.

\noindent \textbf{Genuinely personal data.} A small minority of benchmarks collects real user data, including ATM-Bench, whose four-year archive spans 6,741 emails, 3,759 images, and 533 videos with human-annotated QA and evidence chains~\cite{mei2026according}, and the Personalized Driving Dataset, which records 30 drivers on CARLA routes with steering rigs, logging trajectories at 5\,Hz across 20 routes and four scenario types~\cite{wang2026drive,dosovitskiy2017carla}. The photo suites of MyVLM and Yo'LLaVA remain among the most ecologically valid concept-centric resources~\cite{alaluf2024myvlm,nguyen2024yollava}. These datasets are valuable because no synthesis mediates between the data and the user, but they are the hardest to release, scale, or extend.
\subsection{Metric Definitions and Scoring Protocols}
\label{app:eval-metrics}\label{sec:eval-metrics}

\noindent \textbf{Recognition.} Recognition metrics appear simple (accuracy on presence questions), but the informative quantity is the \emph{joint} behavior on positives and hard negatives. PerVA and PeKit report positive, negative, and weighted accuracies separately~\cite{das2025training,seifi2026personalization}, GDP weights positive and negative identity cases~\cite{ray2026gdp}, and MyVLM-style caption evaluation uses recall of the concept identifier~\cite{alaluf2024myvlm}. Localization sharpens recognition into grounding, for which MC-LLaVA scores multiple-choice localization~\cite{an2024mcllava}, Personal-VCL-Bench reports accuracy at IoU~0.5~\cite{xue2026personal}, and PODS extends to detection and segmentation with AP and F1~\cite{sundaram2025personalized}.

\noindent \textbf{Answer generation.} Free-form personalized text is scored by n-gram overlap (BLEU~\cite{papineni2002bleu}, ROUGE~\cite{lin2004rouge}), embedding similarity (BERTScore~\cite{zhang2020bertscore}), and LLM-as-judge scoring~\cite{zheng2023judging}, as adopted across personalization suites~\cite{shi2025pvchat,li2026longmp,an2026unictokens,nie2026personavlm}, though benchmark-specific refinements often matter more. TAME's state-perception ratios (SPR) decompose accuracy into long-term attribute tracking (SPR-L) and short-term state tracking (SPR-S), the latter requiring detection of recent changes against a stable baseline~\cite{hong2026tameing}. GDP's consistency/update pair measures the stability-plasticity balance of a preference store, where consistency scores penalize forgetting old preferences and update scores penalize ignoring new ones~\cite{ray2026gdp}. CoViP uses word-level F1 and a trigger-recall rate for proactive memory use~\cite{oh2026contextualized}, and PVChat adds entity-specificity and description-completeness scores that isolate whether the model mentions the right person versus whether it describes them thoroughly~\cite{shi2025pvchat}. For trustworthy long-term QA, PersonaTrust~\cite{hong2027personatrust} pairs accuracy across evidence conditions (F-ACC, P-ACC, A-ACC) and conflict awareness (PCA-ACC) with a GPQ decomposition into General Fallback Provision (GFP) and Fallback Transparency (FT), separating whether an assistant gives a generic fallback from whether it discloses that the answer is not grounded in user history.

\noindent \textbf{Image generation and editing.} Personalized generation inherits metrics from subject-driven synthesis~\cite{an2026unictokens,zhong2026unified}, using CLIP-T for prompt alignment, CLIP-I~\cite{radford2021clip} and DINO~\cite{caron2021dino} for subject fidelity, and face similarity~\cite{deng2019arcface} for human concepts. For editing, OmniPBench scores semantic consistency (SEMA-C) and image quality (QUAL-I) over five edit types~\cite{zhong2026unified}. UnifyBench's knowledge-driven track adds GPT-scored checks that images reflect \emph{textual} knowledge (e.g., owner-described accessories), a property invisible to CLIP-style scores~\cite{an2026unictokens,shen2026unisynergy}. VPTT-Bench introduces the VPTT Score, a text-only proxy combining persona alignment, caption-embedding subspace reconstruction, cluster proximity, and a novelty penalty for verbatim caption reuse; validated against over six thousand human ratings (rank correlation approximately 0.68, VLM judges approximately 0.67), it measures indistinguishability from the persona's content rather than subject fidelity~\cite{abdal2026vptt}. VIMG-Bench~\cite{lang2027vimg} introduces VIMG-Score, which scores whether unspecified visual preferences are realized via soft MLLM-VQA probabilities aggregated as an arithmetic mean (VScore-P, per-preference) and a stricter geometric mean (VScore-S, joint specification realization).

\noindent \textbf{Action.} Embodied benchmarks score success in closed loop, but personalization demands instance-sensitive variants. VAP reports the correct-object manipulation rate alongside overall success rate, since a policy can ``succeed'' by grasping the wrong object~\cite{lee2026bring}, and MEMENTO reports personalization-conditioned success over single-memory and joint-memory tasks~\cite{kwon2026embodied}. Drive-My-Way layers style on top of safety, combining Bench2Drive closed-loop scores~\cite{jia2024bench2drive} with style-alignment ratings, comfort, efficiency, and human studies of whether behavior is recognizable as a specific driver's~\cite{wang2026drive}.

\noindent \textbf{Retrieval and memory.} Memory-augmented systems are scored end-to-end (answer quality) and diagnostically (evidence quality). ATM-Bench couples answer scores with evidence recall and Joint@10, a composite that rewards a system only when both the generated answer is acceptable \emph{and} the retrieved evidence set (top ten items) contains the annotated ground-truth sources. A system that produces correct text from hallucinated or irrelevant provenance therefore scores zero, making Joint@10 the strictest available test of grounded personal memory~\cite{mei2026according}. EgoMemory uses mean recall at $k$ for episodic clip retrieval across 639 queries~\cite{tang2026egomemory}. Recommendation benchmarks reuse ranking metrics such as Recall@$k$, MRR, and NDCG~\cite{jarvelin2002ndcg,wang2025muse,chen2026vragent}.

\subsection{Empirical Lessons and Pitfalls of Existing Studies}
\label{sec:eval-pitfalls}

The benchmarks have accumulated enough independent results that regularities are visible. We distill them into four \emph{empirical lessons}, findings that replicate across benchmarks and should inform system design, and four \emph{methodological pitfalls}, construction flaws that can make reported numbers mean less than they appear to.

\noindent \textbf{Lesson 1: negative design determines difficulty.} Personalization failures are dominated by confusion with similar non-targets, so a benchmark's difficulty tracks its negatives far more than its size. PeKit distinguishes hard negatives, other-category negatives, and fakes~\cite{seifi2026personalization}, while MMPB includes suppression tasks where the model must \emph{not} mention an enrolled concept~\cite{kim2025mmpb}. P-Bench pairs answerable questions with adversarial unanswerable ones and reports a rejection rate, treating abstention as a first-class outcome~\cite{pi2024personalized}, and LongMP-Bench scores abstention and distraction resistance~\cite{li2026longmp}. PersonaTrust~\cite{hong2027personatrust} sharpens this axis to open-ended evidence calibration: frontier MLLMs and long-term baselines score high on general fallback provision (GFP) yet low on fallback transparency (FT), overstating their familiarity with users, and frequently accept contradictory premises in NQ instead of verifying them against history. Suites that lack such controls, by contrast, saturate quickly and overstate progress.

\noindent \textbf{Lesson 2: having context is not using it.} Supplying the relevant personal evidence does not ensure it is exploited. Personal-VCL-Bench documents a gap between having and using visual context~\cite{xue2026personal}, and MyEgo shows that even with relevant evidence provided, gains decay with temporal distance and frontier models trail humans by 40 to 50 points~\cite{xiao2026ego}. MMPB observes identity consistency eroding across ten distractor turns~\cite{kim2025mmpb}. Across these results, the bottleneck is utilization, not storage or retrieval.

\noindent \textbf{Lesson 3: single-hop recall is nearly solved, but aggregation is the cliff.} Across otherwise unrelated suites, performance collapses at the same point, which is when an answer requires composing multiple pieces of personal knowledge. ATM-Bench reports below twenty percent accuracy on its multi-evidence hard split~\cite{mei2026according}, and MEMENTO agents that recall single memories reliably break down on joint-memory tasks~\cite{kwon2026embodied}. TAME's hard questions, which join short- and long-term attributes, likewise sit far below its easy split~\cite{hong2026tameing}. The consistency of this cliff across archive, embodied, and dialogue settings marks multi-hop personalized reasoning as the field's binding constraint (\Cref{sec:challenge-reasoning}).

\noindent \textbf{Lesson 4: stability and plasticity trade off measurably.} Suites that separate the two consistently find models better at stable knowledge than at change, as TAME reports long-term attribute tracking (SPR-L) well above short-term state tracking (SPR-S)~\cite{hong2026tameing}, GDP's paired consistency and update scores expose systems that either forget old preferences or ignore new ones~\cite{ray2026gdp}, and LongMP-Bench's persona-shift probes test whether superseded facts are actually treated as superseded~\cite{li2026longmp}. Reporting a single aggregate accuracy hides which side of this trade-off a system sacrifices.

\noindent \textbf{Pitfall 1: vision-optional benchmarks.} Because most pipelines caption images, a benchmark can accidentally be solvable without vision. CoViP's diagnostics are designed to rule out textual shortcuts~\cite{oh2026contextualized}, and VisualMem plants facts recoverable only from images, including implicit facts requiring inference~\cite{nguyen2026personal}. A suite without such controls may be measuring text-only personalization with extra steps.

\noindent \textbf{Pitfall 2: generator--judge circularity.} Many suites generate questions with GPT-4o~\cite{openai2024gpt4o} or similar models and then use the same family as evaluator, risking self-preference bias~\cite{panickssery2024selfpreference} on top of the distributional circularity of synthesized histories (\Cref{sec:eval-construction}). The training-side analogue is reward--metric coupling, in which RL recipes optimize the very scorers that benchmarks then report (\Cref{app:mech-training}), so a headline gain can reflect scorer overfitting instead of better personalization.

\noindent \textbf{Pitfall 3: identity contamination.} Suites built from anime or celebrities partly measure whether the backbone knows the identity from pretraining, a risk that author-collected or synthesized-identity data avoids, yet repurposed-corpus benchmarks rarely report a contamination control.

\noindent \textbf{Pitfall 4: fragmented protocols.} Results do not transfer across suites that differ in reference-set size, context budget, and judge protocol. In practice, new methods tend to re-evaluate on the oldest and smallest suites, so the de facto standard of comparison is also the most saturated one.

The trajectory is encouraging, as evaluation has moved from single-turn recognition accuracy toward longitudinal, state-aware, evidence-grounded protocols with negative, abstention, and trustworthiness controls. What remains missing is a benchmark that measures personalization as users experience it, that is, quality, consistency, and trust accumulated over weeks of real interaction, not a snapshot of a simulated past (\Cref{sec:challenge-systems}).

\section{Open Challenges and Future Directions}\label{sec:challenges}

\begin{figure*}[t]
  \centering
  \begin{tikzpicture}[
      font=\footnotesize,
      area/.style={draw=black!50, line width=0.25pt, rounded corners=3pt,
                   inner sep=5pt, align=left, text width=4.85cm},
      link/.style={black!50, line width=0.3pt},
    ]
    \node[draw=black, fill=gray!15, rounded corners=3pt, inner sep=5pt,
          align=center, font=\footnotesize\bfseries] (hub) at (0,0)
          {Open challenges \&\\future directions};
    \node[area, fill=blue!6, anchor=east] (tasks) at (-1.7, 1.35)
          {\textbf{Broader task scenarios \mbox{(\Cref{sec:challenge-tasks})}}\\[1pt]
           multimodal creation \textbullet\ proactive assistance \textbullet\ cross-device continuity \textbullet\ audio \& 3D \textbullet\ personalized agents};
    \node[area, fill=green!6, anchor=west] (reason) at (1.7, 1.35)
          {\textbf{Multi-hop reasoning \mbox{(\Cref{sec:challenge-reasoning})}}\\[1pt]
           multi-evidence aggregation \textbullet\ conflict resolution \textbullet\ knowledge-graph memory \textbullet\ long-horizon RL};
    \node[area, fill=orange!10, anchor=east] (trust) at (-1.7, -1.35)
          {\textbf{Trustworthy personalization \mbox{(\Cref{sec:challenge-trust})}}\\[1pt]
           bias amplification \textbullet\ sycophancy bounds \textbullet\ multimodal unlearning \textbullet\ on-device privacy};
    \node[area, fill=red!6, anchor=west] (sys) at (1.7, -1.35)
          {\textbf{Systems \& evaluation \mbox{(\Cref{sec:challenge-systems})}}\\[1pt]
           shared protocols \textbullet\ prospective benchmarks \textbullet\ serving at scale \textbullet\ unified user models};
    \draw[link] (hub) -- (tasks.east);
    \draw[link] (hub) -- (reason.west);
    \draw[link] (hub) -- (trust.east);
    \draw[link] (hub) -- (sys.west);
  \end{tikzpicture}
  \caption{Four areas of open challenges and future directions for personalized MLLMs.}
  \Description{A hub-and-spoke diagram. A central node, open challenges and future directions, links to four boxes, each listing its directions: broader task scenarios, multi-hop reasoning, trustworthy personalization, and systems and evaluation.}
  \label{fig:challenges}
\end{figure*}
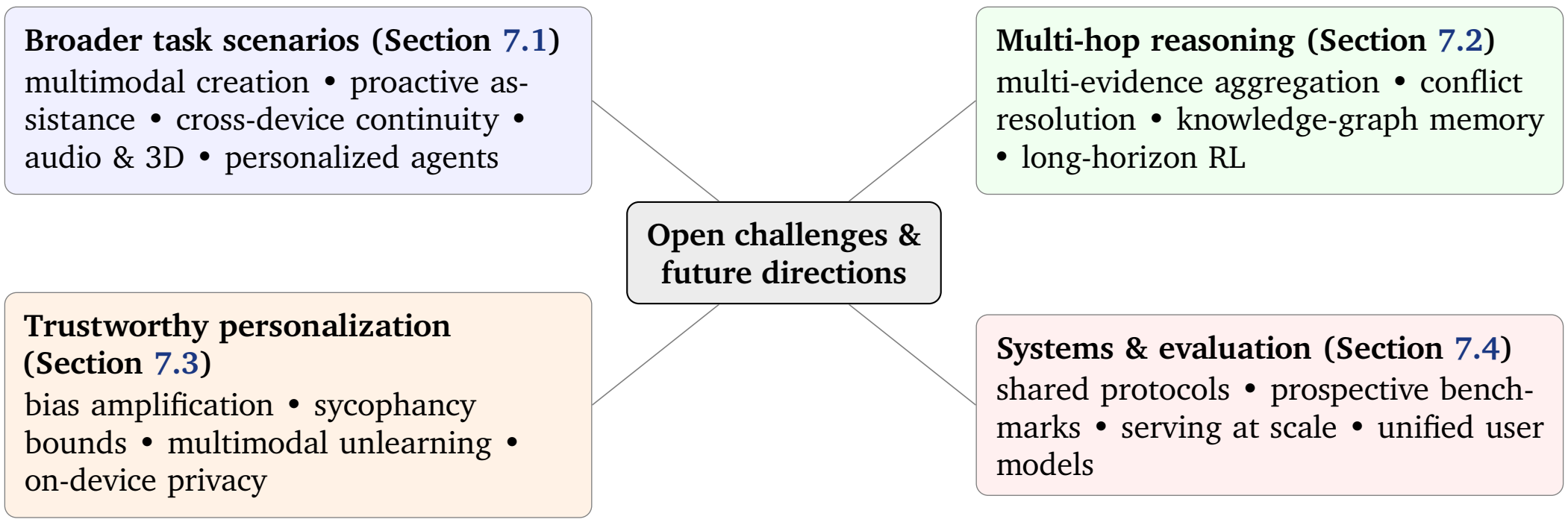

The preceding sections reveal a field in rapid transition, as early work focused almost exclusively on static, entity-centric registration, while recent systems increasingly target dynamic, user-centric modeling that spans bounded personal contexts and continuously growing interaction histories.  Yet this broadening trajectory exposes significant open problems at the intersection of capability, reasoning, trust, and infrastructure.  We organize the most pressing challenges into four areas, namely broader task scenarios, multi-hop personalized reasoning, trustworthy personalization, and systems and standardized evaluation.  This section discusses each area with supporting evidence and summarizes the resulting future directions in \Cref{fig:challenges}.

\Cref{fig:challenges} summarizes the four areas introduced in \Cref{sec:challenges}, and the subsections discuss each area.

\subsection{Task Coverage Gaps and Additional Modalities}\label{app:challenges}\label{sec:challenge-tasks}

Existing personalization methods overwhelmingly address question answering and captioning about personal concepts or histories.  Real-world assistants, however, must support far richer interaction modes.  Personalized multimodal \emph{creation} beyond static subject synthesis remains narrow, currently represented by PerTouch's scene-keyed retouching agent~\cite{chang2026pertouch} and VIMGer's long-term visual imagination~\cite{lang2027vimg}, while broader workflows such as coding tools grounded in personal diagrams or writing assistants drawing on personal visual assets remain untouched.  Proactive personalization, in which the model volunteers relevant information without an explicit query, has been probed only through CoViP's trigger-recall diagnostic~\cite{oh2026contextualized}, and no system yet evaluates when proactive suggestions are welcome versus intrusive.  Cross-device continuity, where a user model seamlessly follows its owner across phone, glasses, and vehicle, is assumed away by current single-source evaluation setups.  Entire modalities are absent, since audio appears in no current method despite mature audio-language backbones~\cite{chu2024qwen2audio} and voice being the dominant assistant interface, and 3D/spatial signals surface only through embodied simulators~\cite{kwon2026embodied}.
Personalized image editing is limited to OmniPersona~\cite{zhong2026unified}, PerTouch's retouching agent~\cite{chang2026pertouch}, and VPTT's persona-conditioned evaluation~\cite{abdal2026vptt}, and personalized action is limited to object manipulation in VAP~\cite{lee2026bring}, style-conditioned driving in Drive-My-Way~\cite{wang2026drive}, and memory-guided rearrangement in MEMENTO~\cite{kwon2026embodied} and POLAR~\cite{lee2026personalizing}.  Yet the understanding-generation synergy demonstrated by UniCTokens~\cite{an2026unictokens} suggests that unified backbones can amortize a single personal representation across all output modalities.  The natural endpoint is a personalized agent that acts on the user's physical and digital environments under user-specific constraints learned from experience, but reaching it requires extending personal representations from recognition-grade to generation-grade fidelity and extending evaluation from single-turn outputs to closed-loop task success.

\subsection{Evidence for Multi-Evidence Reasoning}\label{sec:challenge-reasoning}

Current personalization follows a dominant single-hop pattern, in which the system recognizes the enrolled entity, retrieves the matching record, and generates an answer conditioned on that single piece of evidence.  This suffices for factoid queries (``What breed is my dog?'') but fails when answers require composing multiple pieces of personal knowledge.  ATM-Bench~\cite{mei2026according} reports below twenty percent accuracy on its hard split, where answers demand multi-evidence aggregation and conflict resolution.  Agents that recall single memories reliably in MEMENTO break down on joint-memory tasks~\cite{kwon2026embodied}.  TAME's hard questions, which require joining short-term and long-term user attributes, remain far below performance on its easy split~\cite{hong2026tameing}.  On the training side, Sync-R1~\cite{shen2026unisynergy} demonstrates that reinforcement learning can teach models to reason from stored facts toward held-out conclusions, but only within a regime of roughly twenty concepts.
The most promising direction is compositional retrieval-and-reasoning over structured personal stores.  The knowledge-graph memories of GDP~\cite{ray2026gdp} and POLAR~\cite{lee2026personalizing} provide a suitable substrate, and combining them with reinforcement objectives defined over long-horizon, multi-evidence chains (in place of single-answer rewards) would move the field beyond single-hop recall.

\subsection{Fairness, Privacy, and User Control}\label{sec:challenge-trust}

Personalization concentrates exactly the data a user would least want exposed, such as faces of family members, the interior of a home, and years of egocentric video, all retained indefinitely in the persistent stores described in \Cref{sec:mechanisms}.  Three risks demand systematic treatment.

\noindent \textbf{Bias amplification.}  Conditioning responses on inferred demographics can degrade fairness, particularly in social robotics and recommendation contexts where visual appearance drives the inference.  User-VLM~360's preference-optimization-based bias mitigation~\cite{rahimi2025user} is the sole systematic attempt to address this problem, leaving the issue largely open for the broader field.

\noindent \textbf{Over-personalization and sycophancy.}  A model that consistently mirrors its user's inferred preferences shades into sycophancy~\cite{sharma2024sycophancy}.  \citet{kirk2024benefits} argue that personalization requires explicit bounds, not merely fidelity metrics, to prevent reward hacking on user agreement. PersonaTrust~\cite{hong2027personatrust} exposes this failure concretely in long-term multimodal assistants, where models project a \emph{false sense of familiarity} by presenting ungrounded generic answers as personalized and endorsing immediate user premises that conflict with recorded history. Although training-free safeguards such as PR-Calibrator mitigate these errors, calibrating personal-knowledge boundaries intrinsically remains an open problem.

\noindent \textbf{Leakage and the right to be forgotten.}  Per-concept parameters, soft prompts, and memory entries memorize the user.  Deleting a person (the multimodal right to be forgotten) requires machine unlearning~\cite{xu2024unlearning} applied over adapters, token embeddings, and retrieval stores, a problem no existing method addresses.  On-device personalization, made feasible by training-free mechanisms such as PeKit~\cite{seifi2026personalization} and R2P~\cite{das2025training}, would mitigate some cloud-side risks by keeping sensitive data local.

\subsection{Protocol Design and Deployment Constraints}\label{sec:challenge-systems}

\noindent \textbf{Standardized protocols.}  The evaluation landscape remains fragmented across mutually incompatible settings, where differing enrollment inputs, context budgets, and judge protocols make strict end-to-end comparison between methods impossible, and even benchmarks targeting the same capability differ enough in reference set size and question format that results do not transfer (\Cref{sec:eval-pitfalls}).  Synthetic-data circularity compounds the problem, because the same frontier models (typically GPT-4o~\cite{openai2024gpt4o}) generate training data, benchmark questions, and judge verdicts, risking evaluations that reward stylistic proximity to the generator over genuine personalization quality.  Shared enrollment interfaces, disclosed judge configurations, and routine contamination controls are prerequisites for the field's results to accumulate, not merely multiply.

\noindent \textbf{A real long-context benchmark, not a synthetic past.}  \Cref{sec:eval-pitfalls} closed by observing that no benchmark yet measures personalization as users experience it.  The root cause is that every current long-context suite is synthetic at its core, since personas are built from trait inventories, histories are model-written dialogues~\cite{nie2026personavlm,li2026longmp,hong2026tameing,oh2026contextualized}, timelines are generated~\cite{nguyen2026personal} or spliced into existing conversation corpora~\cite{feng2026m2a}, and ``personal'' identities are borrowed from movies and anime (\Cref{sec:eval-construction}).  Even ATM-Bench~\cite{mei2026according}, the most personal resource, freezes a retrospective archive.  Synthesis is what makes these suites buildable, since facts can be planted and evidence localized.  Yet it fixes what a personalization benchmark must leave open.  A simulated past is complete, contradiction-free except where contradictions were deliberately planted, and distributionally regular in ways that real interaction logs never are.  Evaluation on such a past is circular, because the models being tested partly share the priors of the models that wrote it.  The missing artifact is a \emph{prospective} benchmark built from real longitudinal use.  A cohort of consenting users would interact with deployed systems over weeks, and evaluation would track the quality, consistency, and trust that accumulate, including whether the system detects preference drift it was never told about and whether its memory remains trustworthy as evidence ages.  The obstacles are substantial and include consent and privacy, per-user variance that demands larger cohorts, and the irreproducibility of a lived past.  Releasing the interaction logs with a standardized replay protocol would partially recover comparability without giving up realism.  Until such a benchmark exists, reported progress measures how well systems reconstruct a simulated past, not how well they serve an actual user.

\noindent \textbf{Serving personal state at scale and edge--cloud collaboration.}  On the serving side, per-user state must be stored, retrieved, updated, and isolated at the scale of millions of concurrent users, raising systems challenges around cold-start latency, incremental updates without full recomputation, and cross-user isolation that research prototypes defer.  Keeping raw lifelong histories on cloud servers compounds both inference cost and privacy exposure.  Decoupling lightweight local history processing from cloud frontier reasoning offers a promising architectural remedy: SMILE~\cite{lang2027smile} shows that a small MLLM can distill raw multimodal histories just-in-time and transmit only a small fraction of the context to a frozen frontier reasoner without sacrificing accuracy.  Extending such small--large collaboration into edge--cloud deployments, where raw personal logs remain on-device and only minimized, sanitized evidence crosses to the cloud, could jointly address latency, cost, and privacy, though formal privacy guarantees over the distilled handoff remain largely unexplored.

\noindent \textbf{Unified user models.}  Today, a user's registered pet, their stated dietary preference, and years of personal photos are handled by disjoint mechanisms. No system serves all three personalization targets of \Cref{sec:targets}, namely enrolled concepts, bounded personal context, and a continuously growing interaction history, within a single framework.  GDP's preference graph grown from concept recognition~\cite{ray2026gdp} and PersonaVLM's personality estimates layered over episodic memory~\cite{nie2026personavlm} represent first steps toward unified stores.  Lifelong user models need principled update and forget semantics~\cite{zheng2025lifelong} that specify when to incorporate new evidence, what to discard, and how to distinguish a stored fact that has been superseded from one that is merely unmentioned.  Benchmarks must evolve correspondingly, measuring temporal consistency, preference drift detection, and graceful forgetting beyond static held-out accuracy alone.

\section{Conclusion}\label{sec:conclusion}

This paper reviews MLLM personalization, the adaptation of general-purpose MLLMs into assistants grounded in a user's concepts, preferences, and interaction histories.
We formulate three personalization targets by the amount and persistence of the personal context they require, describe five capabilities of personalized MLLMs, and classify methods under two complementary taxonomies, one for where the personal signal enters the model and one for when training occurs.
Future work should broaden task and modality coverage, strengthen multi-hop reasoning and evidential calibration over evolving personal histories, advance privacy-preserving edge--cloud serving, and build shared benchmarks from real long-term use.

\section*{Limitations}

This study has several limitations.
First, MLLM personalization is moving quickly, and many of the included methods and benchmarks are recent preprints. Our coverage reflects the literature available at the time of writing, and some concurrent work is inevitably missing.
Second, we focus on personalized assistants on MLLM backbones. Subject-driven image generation with diffusion models alone and personalization of text-only LLMs are discussed only as related lineages, and modalities such as audio and 3D are largely absent because the selected literature rarely addresses them.
Third, assigning a method to a signal pathway and a training regime involves judgment, since many systems combine several mechanisms. We classify each method by its primary mechanisms, and other reasonable assignments exist.
Finally, we do not conduct a unified re-evaluation. Existing benchmarks differ in enrollment inputs, context budgets, and judge protocols, so empirical trends we discuss rely on numbers reported in original papers and should not be read as a controlled comparison.

\clearpage
\bibliography{main}
\end{document}